\documentclass[10pt,twocolumn,letterpaper]{article}

\usepackage[pagenumbers]{cvpr} %

\usepackage{currfile} %

\usepackage{caption} %

\usepackage[T1]{fontenc} %
\usepackage{booktabs} \usepackage{pifont} \usepackage{graphicx} \usepackage{multirow}
\usepackage{adjustbox}
\usepackage{colortbl} %
\usepackage{microtype}

\renewcommand{\paragraph}[1]{\vspace{.5em}\noindent\textbf{#1.}}

\usepackage{xspace}
\newcommand{\thename}{TORVIC\xspace}

\newcommand{\projectpage}{\href{https://lvsn.github.io/TORVIC/}{project page}\xspace}
\newcommand{\projecturl}{{\urlstyle{same}\url{https://lvsn.github.io/TORVIC/}}}

\definecolor{cvprblue}{rgb}{0.21,0.49,0.74}
\usepackage[pagebackref,breaklinks,colorlinks,allcolors=cvprblue]{hyperref}

\title{\thename: Passive 6-DoF Tracking of Novel Objects Under Fast Motion with RGB and Events}

\author{Jonathan Roussel$^{1}$ \qquad Simon Roy$^{2}$ \qquad Jean-Fran\c{c}ois Lalonde$^{1}$\\
$^{1}$Universit\'e Laval \qquad $^{2}$Defence Research and Development Canada}

\begin{document}
\maketitle
\begin{abstract}

Tracking the six-degree-of-freedom (6-DoF) pose of novel objects is essential for robotics and augmented reality. However, many state-of-the-art approaches rely on active depth sensors, which are emissive, bulky, and often unreliable on reflective or transparent surfaces. Passive RGB trackers avoid active depth but suffer from motion blur and from depth drift, \ie, accumulated error along the optical axis.
We present \thename, a learning-based RGB-event tracker that generalizes to novel objects given only their CAD model, without depth sensors or stereo triangulation.
\thename fuses events directly into the refiner and uses event-based frame reconstructions to add pose updates between RGB frames. A segmentation-based scale cue, applied continuously during tracking, corrects the depth drift using the object's known metric size. We also introduce \thename-E, an event-only variant that drops the RGB stream altogether.
On the real-world Event6D dataset, \thename reaches 71.3 ADD-S AUC (0.1\,m maximum threshold), 16.4 points above the strongest passive event-based baseline, with 56\% fewer tracking failures. On the 20\% fastest frames, \thename-E is the most accurate passive tracker, with 76.1 ADD-S AUC.
See our project page at \projecturl.

\end{abstract}

\section{Introduction}
\label{sec:intro}

Six-degree-of-freedom (6-DoF) object pose tracking is a key component of robotic manipulation~\cite{thalhammer2024challenges, kappler2018real, wen2022catgrasp, wen2022you} and augmented reality (AR)~\cite{marchand2016pose}, where objects must be tracked accurately in real time.
RGB-D methods~\cite{wen2020se3tracknet, wen2024foundationpose, wen2021bundletrack, wen2023bundlesdf}, which rely on color images and active depth sensors, offer accurate pose tracking in a variety of scenarios. However, the depth modality is not always available or reliable. Active depth sensors can
interfere with other sensors when several operate in the same scene~\cite{dubeau2020rgbde,maimone2012inter,halmetschlager2019empirical},
fail on reflective and transparent surfaces~\cite{thalhammer2024challenges,halmetschlager2019empirical,sajjan2020cleargrasp}, and add bulk and power draw that small or wearable platforms cannot afford~\cite{noraky2020lowpower}.
Furthermore, active depth sensors may be unsuitable in settings where light emissions are undesirable~\cite{nrc2014laserradar}. Considering these limitations and use cases, we focus on 6-DoF object pose tracking using passive sensors exclusively.
Typical passive RGB methods~\cite{wang2023deepac,nguyen2025gotrack,deng2025monotracker} have two main failure modes: (1) motion blur caused by fast motion relative to the camera's exposure time~\cite{yoon2026egoxtreme}, and (2) depth drift, \ie, a progressive error in the translation along the optical axis, since depth is hard to infer from a single RGB image~\cite{manhardt2018deep}.

\begin{figure}[t]
  \centering
  \includegraphics[width=\linewidth]{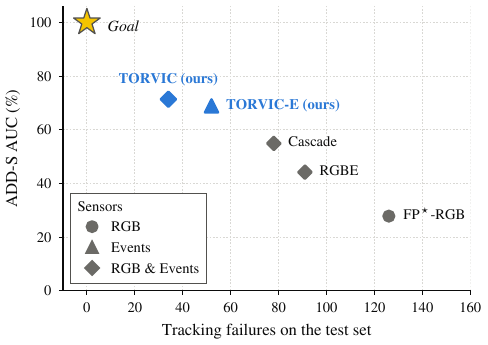}
  \caption{Tracking failures vs.\ ADD-S AUC on the Event6D dataset~\cite{kang2026event6d} for methods using passive sensors (RGB and/or event cameras) only. ADD-S AUC is the area under the accuracy--threshold curve of the average closest-point distance between model points, up to a 0.1\,m threshold. All methods use the same budget of two refiner passes per RGB frame. Cascade is inspired by~\cite{dubeau2020rgbde}, RGBE is an event-compatible modified version of~\cite{wen2024foundationpose}, and FP$^\star$-RGB is an RGB-only fine-tuned version of~\cite{wen2024foundationpose}. See text for details.}
  \label{fig:teaser}
\end{figure}

Event cameras, which asynchronously capture brightness changes at high temporal resolution, are robust to motion blur~\cite{tenzin2024application,chakravarthi2024recent,gallego2022survey}.
However, existing event-based trackers are either not learning-based (and thus less robust to adverse conditions)~\cite{glover2024edopt,liu2024optical,kang2024direct,kang2026eventbased}, instance-specific~\cite{dubeau2020rgbde}, or dependent on depth~\cite{dubeau2020rgbde,kang2026event6d,li2023hybrid} or stereo triangulation~\cite{yang2026posestreamer}.
While the event camera solves the first failure mode, it provides neither metric depth information nor appearance when the scene is static. Pairing this sensor with a conventional RGB camera allows us to leverage the strengths of both sensors to tackle the failure modes of passive trackers.

We propose \thename: \textbf{T}racking \textbf{O}bjects with a \textbf{R}etina-inspired \textbf{VI}sion \textbf{C}amera, a data-driven RGB-event 6-DoF tracker that can handle novel objects (unseen during training) given only their CAD model, without relying on depth sensors or stereo triangulation. \thename feeds both modalities to a
render-and-compare refiner, adds pose updates from reconstructed frames between RGB frames, and corrects the predicted distance to the object with a segmentation-based scale cue. We also study an event-only variant, \thename-E, where the RGB frames are replaced by event-based frame reconstructions, for setups without a usable RGB stream. Our contributions are as follows:
\begin{enumerate}
  \item A learning-based RGB-event 6-DoF tracker for novel objects using only passive sensors, with no active depth sensor or stereo triangulation, and a competitive event-only variant that does not use RGB frames.
  \item An analysis of event integration showing that direct fusion and frame reconstruction are complementary, giving gains far larger than the sum of their individual effects.
  \item A continuous segmentation-based scale cue that reduces the depth drift of passive trackers.
  \item State-of-the-art results on the Event6D dataset~\cite{kang2026event6d}, with 56\% fewer tracking failures and an ADD-S AUC 16.4 points higher than the best passive baseline~(\cref{fig:teaser}).
\end{enumerate}
Code will be made publicly available to encourage future work in the area.

\section{Related work}
\label{sec:relatedwork}

\paragraph{6-DoF pose estimation}
Single-image 6-DoF object pose estimation has progressed from instance-level models~\cite{xiang2018posecnn,peng2019pvnet,wang2021gdrnet}, which must be retrained to handle a new object, to methods that handle novel objects, given their CAD model~\cite{labbe2022megapose,nguyen2024gigapose,ornek2024foundpose,lin2024sam6d,moon2024genflow,wen2024foundationpose}.
Many follow a coarse-to-fine scheme, in which a coarse pose is iteratively refined by render-and-compare strategies~\cite{li2018deepim,labbe2020cosypose,labbe2022megapose,nguyen2024gigapose, wen2024foundationpose}.
Running independently on each frame, these methods are often slow and temporally inconsistent. Additionally, due to motion blur, pose estimators typically fail to maintain accurate predictions in fast-motion scenarios~\cite{yoon2026egoxtreme}.

\paragraph{6-DoF pose tracking}
Temporal tracking instead assumes the initial pose of the object is known (for example, from a pose estimation approach) and updates it in subsequent frames using the previous pose as a prior.
By limiting the search to a neighborhood around the previous object location, trackers tend to be faster and temporally more consistent than estimators.
Classical trackers align a known model to keypoints~\cite{vacchetti2004stable} or edges~\cite{harris1990rapid,drummond2002realtime}, or track it by direct alignment between consecutive frames~\cite{seo2016direct}. While they require no training, their handcrafted cues are less robust than learned features under motion blur, occlusions, and large displacements.
Learning-based trackers first targeted instance-level tracking~\cite{garon2017deep,wen2020se3tracknet} and have since been extended to novel-object tracking~\cite{garon2018framework,wen2021bundletrack,wen2023bundlesdf,wen2024foundationpose,opra2026robust}. These methods are more robust than classical trackers, but they typically rely on RGB-D sensors.
Passive RGB-only trackers~\cite{nguyen2025gotrack,deng2025monotracker} remove the dependency on depth cameras, but must infer the distance from the object's apparent size~\cite{guo2025rgbtrack}.
These methods rely on conventional cameras, whose limited frame rate and exposure time cause large inter-frame displacements and motion blur under fast motion. They are thus limited to slow motion and yield larger errors than their active RGB-D counterparts. In this paper, we show that fast-moving objects can be tracked accurately by combining event and RGB cameras, yielding an approach based entirely on passive sensors.

\paragraph{Event cameras}
Event cameras~\cite{tenzin2024application,chakravarthi2024recent,gallego2022survey} are bio-inspired sensors that asynchronously report per-pixel brightness changes. These events can be processed sparsely with spiking~\cite{iaboni2024snnreview} or graph~\cite{schaefer2022aegnn,gehrig2024nature} neural networks, which can greatly reduce the computation compared to dense networks.
However, these networks still trail dense, frame-based architectures in
accuracy and are harder to train~\cite{gehrig2023rvt}.
Converting events into image-like tensors instead allows reusing mature architectures and pretrained weights~\cite{zheng2023dlsurvey}, at the cost of discarding some of the information in the event stream. Event frames accumulate events into a binary image~\cite{rebecq2017evo} or per-pixel counts, optionally per polarity~\cite{maqueda2018steering}, but lose the timing within the window. Time surfaces~\cite{benosman2014flow,lagorce2017hots,manderscheid2019speed} store the latest event timestamp per pixel, usually dropping polarity and older events. Ordinal surfaces~\cite{glover2022luvharris,gava2022puck,glover2024edopt} decay values per new event and keep neither timestamp nor polarity information. Voxel grids~\cite{zhu2019unsupervised} keep polarity and coarse timing by distributing events over a fixed number of temporal bins. Learning-based representations either optimize the sparse-to-dense conversion end-to-end~\cite{gehrig2019est} or reconstruct intensity images from event streams~\cite{rebecq2019e2vid}.

\paragraph{Event-based 6-DoF object pose trackers}
Classical methods typically rely on geometric cues such as edges or corners to align a known model to the events~\cite{glover2024edopt,liu2024optical,kang2024direct,liu2024line, wang2026keypoint,kang2026eventbased,li2021tracking}.
The performance of these trackers is limited by the reliability of the geometric cues~\cite{liu2024line} and the local pose search, which can lose the target under fast motion~\cite{glover2024edopt}.
Learning-based methods are more robust to motion blur and high speed, but are instance-level~\cite{dubeau2020rgbde}, require depth~\cite{dubeau2020rgbde,kang2026event6d,li2023hybrid}, or rely on stereo triangulation~\cite{yang2026posestreamer}.
Few 6-DoF object pose tracking datasets include events. Datasets such as E-Pose~\cite{hay2025epose}, EDOPT~\cite{glover2024edopt}, and 5events16~\cite{kang2026eventbased} contain only events, limiting the evaluation of RGB-event trackers.
While RGB-D-E~\cite{dubeau2020rgbde} contains RGB, depth, and events, it is no longer available. YCB-Ev~\cite{rojtberg2024ycbev} contains RGB, depth, and events for 21 objects, but the scenes are mostly static and the annotation accuracy is limited.
MTEvent~\cite{awasthi2025mtevent} is a recent 16-object dataset that contains RGB and stereo event streams in fast-motion scenarios, but its annotations show significant drift. In this work, we instead rely on the recent Event6D dataset~\cite{kang2026event6d}, which contains real RGB-D-E sequences involving fast hand-held manipulation of 14 objects, and present an approach relying solely on passive RGB and event sensors that still competes with depth-based baselines.

\section{Approach}
\label{sec:approach}

\begin{figure*}[t]
  \centering
  \includegraphics[width=\linewidth]{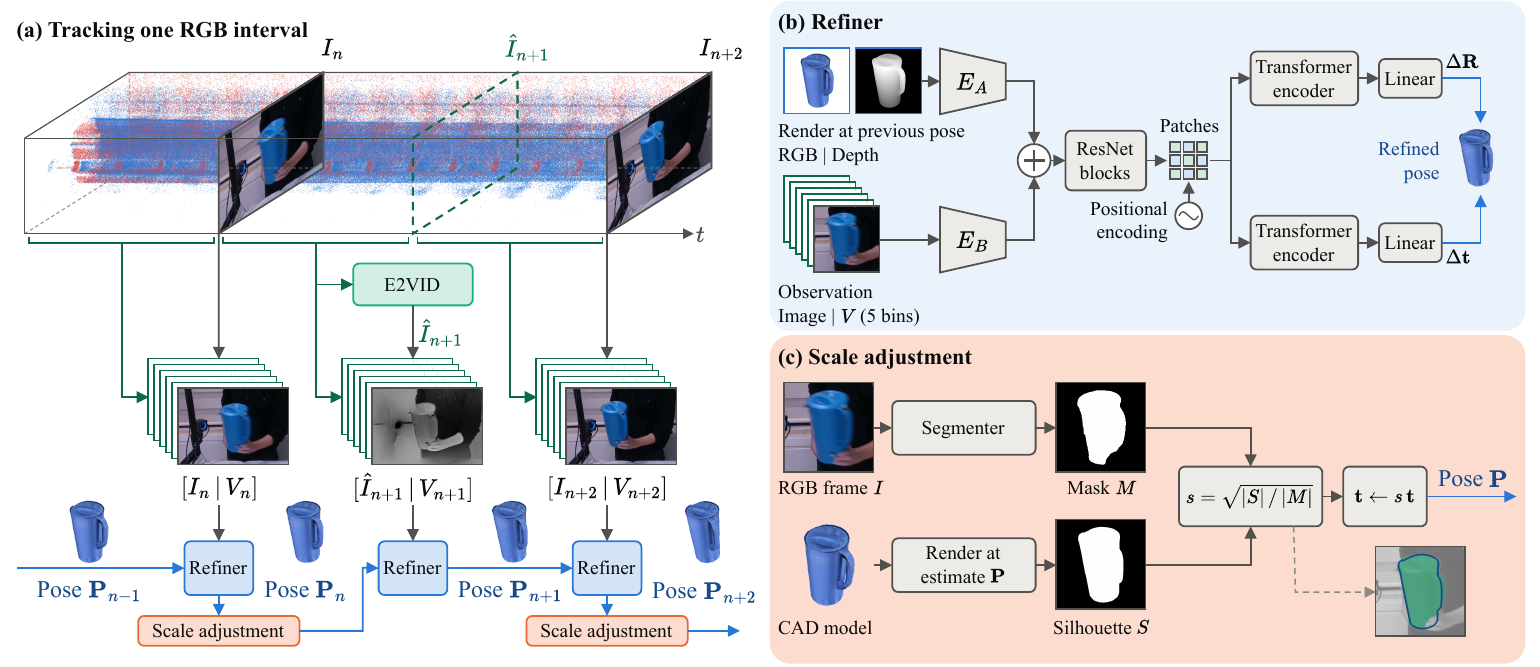}
  \caption{\textbf{Overview of \thename.} \thename tracks a novel object from RGB frames and events only, updating the pose twice per RGB frame.
  \textbf{(a)} Events are voxelized into half-frame windows. At RGB instants, the refiner sees $[I_{n}\,|\,V_{n}]$. Halfway between frames, E2VID~\cite{rebecq2019e2vid} reconstructs $\hat{I}_{n+1}$ from events and the refiner sees $[\hat{I}_{n+1}\,|\,V_{n+1}]$.
  \textbf{(b)} The refiner follows FoundationPose~\cite{wen2024foundationpose}: the rendering at the previous pose and the observation are encoded, fused, and regressed into $\Delta\mathbf{R}$ and $\Delta\mathbf{t}$.
  \textbf{(c)} After each RGB step, the translation is rescaled along the viewing ray by $s=\sqrt{|S|/|M|}$ (clamped to $\pm2\%$), comparing the segmenter mask $M$ with the rendered silhouette $S$. \thename-E uses the E2VID frame at all steps.}
  \label{fig:overview}
\end{figure*}

We propose an approach for 6-DoF object pose tracking using only passive sensors. Given the object's 3D model and an initial pose, it predicts a pose update at and between every RGB frame (\cref{fig:overview}).

\subsection{Assumptions and approach overview}

As in most 6-DoF tracking works~\cite{garon2018framework,wen2024foundationpose}, we assume knowledge of a metric-scale CAD model of the object and its initial pose in the sequence, but do not assume knowledge of the object during training. Our goal is therefore to estimate the \emph{change} in object pose $\Delta\mathbf{P} = [\Delta\mathbf{R}\,|\,\Delta\mathbf{t}]$ at each time step, such that the new pose is $\mathbf{P}_{n} = \Delta \mathbf{P} \mathbf{P}_{n-1}$. Here, $\mathbf{R}$ and $\mathbf{t}$ represent rotation and translation, respectively.
We assume access solely to \emph{passive} sensors, specifically RGB and event cameras, which are both geometrically calibrated and temporally aligned.

Our proposed approach is illustrated in \cref{fig:overview}a. A render-and-compare refiner network, based on FoundationPose~\cite{wen2024foundationpose}, is run twice for each interval between two RGB frames. At time $n$, it accepts as input the current RGB image $I_n$ along with all events received since the previous update $n-1$, converted to a voxel grid $V_n$ (see below). The refiner (\cref{fig:overview}b) predicts a pose update from the concatenated $[I_n\,|\,V_n]$, which is then passed to the segmentation-based scale-cue adjustment (\cref{fig:overview}c) to correct the depth drift. Halfway between two RGB frames (time $n+1$ in \cref{fig:overview}a), E2VID~\cite{rebecq2019e2vid} provides a reconstructed grayscale frame $\hat{I}_{n+1}$ from $V_{n+1}$, which replaces the RGB frame in the refiner input. The refiner then predicts the pose update from the concatenated $[\hat{I}_{n+1}\,|\,V_{n+1}]$.
To isolate the contribution of the RGB frames, we also consider \thename-E, which uses the E2VID reconstruction $\hat{I}_n$ in place of $I_n$ at every update and runs the scale-cue segmenter on these reconstructed frames at the same 30\,Hz timestamps. All other components are unchanged.

Given the previous pose $\mathbf{P}_{n-1}$ and the object's CAD model, the refiner compares the observation $[I_n\,|\,V_n]$ with the rendering of the object at $\mathbf{P}_{n-1}$ following the render-and-compare approach of FoundationPose.
The model's inputs are cropped around the object's projected bounding box with a 20\% margin and resized to $160\times160$ pixels.
We use two separate encoders to accommodate the different input channels: one for the RGB-D input and one for the RGB-event input (\cref{fig:overview}). Note that the RGB-D input is rendered from $\mathbf{P}_{n-1}$ and is not given by a depth sensor.

\subsection{Event voxelization and alignment}

Each event is represented as a tuple $e = (x, y, t, p)$, where $(x, y)$ are the pixel coordinates, $t$ the timestamp, and $p \in \{-1, +1\}$ the polarity.
As in \cite{zhu2019unsupervised}, events are converted into a voxel grid $V_n\in\mathbb{R}^{B\times H\times W}$ with $B=5$ temporal bins by rescaling the timestamps of the $N$ events of the window, sorted so that $t_1\le\dots\le t_N$, to the bin axis:
\begin{equation}
  t^{*}_j=(B-1)\,\frac{t_j-t_1}{t_N-t_1} \,,
\end{equation}
and each event adds its polarity to the two nearest bins with a linear (triangle) kernel:
\begin{equation}
  V_n(b,x,y)=\sum_{j=1}^{N}p_j\,\kappa\bigl(b-t^{*}_j\bigr)\,\delta_{x,x_j}\,\delta_{y,y_j}\,,
\end{equation}
where $\kappa(\tau)=\max(0,1-|\tau|)$, $b=0,\dots,B-1$, and $\delta$ is the Kronecker delta.
To generate intermediate frames $\hat{I}$, we use E2VID, which takes as input the voxel grid and outputs a reconstructed grayscale image, replicated three times to match the expected 3-channel input format of the refiner.

Our approach assumes aligned RGB and event data, which can be provided by some sensors~\cite{li2015rgbwdavis,scheerlinck2019ced,kodama2023hybrid,guo2023threewafer}. When two separate RGB and event cameras are used, as in the Event6D dataset~\cite{kang2026event6d},
we use a homography induced by a plane perpendicular to the optical axis at the object's last estimated depth to align both sensors.
While this alignment is exact only for points on the plane, we found that parallax errors on the test objects are minor (under 3\,px misalignment on average) since their depth extent is limited. More details are provided in the supplementary material.

\subsection{Recovering object depth from segmentation}

Without a depth sensor, the translation along the optical axis is typically poorly predicted. We recover it from the known metric scale of the CAD model, following RGBTrack~\cite{guo2025rgbtrack}.
An off-the-shelf video segmenter (specifically, EfficientTAM-Ti~\cite{xiong2025efficienttam}) predicts the object mask $M$, which we compare with the silhouette $S$ rendered from the CAD model at the current pose.
Since the projected area of an object scales with the inverse square of its depth, the ratio of the two areas gives the scale factor $s$, which we use to rescale the translation along the viewing ray:
\begin{equation}
  \mathbf{t}_{\text{new}} = \operatorname{clip}(s,\, 1-\gamma,\, 1+\gamma)\, \mathbf{t}_{\text{est}} \,, \text{with} \, s = \sqrt{\frac{|S|}{|M|}}\,,
\end{equation}
where $\gamma = 0.02$ limits the change to 2\% per update. Here, $\mathbf{t}_{\text{est}}$ and $\mathbf{t}_{\text{new}}$ are the estimated and new translations, respectively.
The updated translation initializes the next refinement step.

Unlike RGBTrack~\cite{guo2025rgbtrack}, which applies the scale-cue adjustment only at initialization and recovery, we apply it at every RGB frame (30\,Hz) during tracking (see \cref{fig:overview}a).
On the first RGB frame, the segmenter is prompted with the object mask rendered from the 3D model at the initial pose $\mathbf{P}_0$. It runs in parallel with the refiner at each RGB update to limit the latency of the scale-cue adjustment (see supplementary material for the pipeline timeline).

\subsection{Training dataset and details}

We train the refiner on the easy variant of the synthetic dataset EventBlender6D~\cite{kang2026event6d} (the other variants have not been released),
which consists of 917 Google Scanned Objects~\cite{downs2022google} rendered with BlenderProc~\cite{denninger2020blenderproc}, and of events simulated with ESIM~\cite{rebecq2018esim}.
We modify the FoundationPose refiner network to use two separate encoders (\cref{fig:overview}b): one for the observation (RGB or E2VID frame and event voxel grid) and one for the rendering, allowing for different input channels.
We initialize the model with the FoundationPose weights and fine-tune the entire network.
Each training sample starts from the ground-truth pose at the beginning of an event window, perturbed by a uniform
rotation of up to $10^\circ$ and a uniform translation of up to $\pm0.1\,d$ per
axis, where $d$ is the object diameter. The refiner predicts the update
$(\Delta\mathbf R,\Delta\mathbf t)$ from this pose to the ground-truth pose at
the end of the window, so it must recover both the object's motion over the
window and the perturbation. To match the inputs seen at test time, the RGB crop
is replaced, with probability $0.5$, by an E2VID reconstruction of the window's
events. The refiner is supervised with
\begin{equation}
  \mathcal{L}_\mathrm{pose} =
  \lambda_t \,\bigl\|\Delta\mathbf t-\Delta\mathbf{t}^\dagger\bigr\|_2^2 +
  \lambda_r \,\bigl\|\Delta\mathbf R-\Delta\mathbf{R}^\dagger\bigr\|_2^2 ,
\end{equation}
where $\Delta\mathbf R$ and $\Delta\mathbf t$ are the predicted updates, and $\Delta\mathbf{R}^\dagger$ and $\Delta\mathbf{t}^\dagger$ are the ground-truth updates. The weights $\lambda_t$ and $\lambda_r$ balance the translation and rotation losses.

\section{Experiments}
\label{sec:exp}

We evaluate \thename and its event-only variant \thename-E on the Event6D dataset~\cite{kang2026event6d}, a recent dataset of fast hand-held object manipulation, against state-of-the-art trackers
(\cref{sec:exp_method,sec:exp_eval}), and ablate our event
integration strategy and scale-cue adjustment (\cref{sec:ablation}).

\subsection{Methodology}
\label{sec:exp_method}

\paragraph{Evaluation dataset}
To evaluate our method and compare it with prior work, we use the Event6D dataset~\cite{kang2026event6d}, which consists of 14 real sequences of 14 distinct objects that are unseen during training. It contains RGB frames, event streams, and depth frames, along with ground-truth 6-DoF poses for each sequence.
The dataset covers a wide range of object speeds, from stationary to fast motion, with ground-truth image speeds ranging from 0 (immobile) to 85.4 pixels per frame.
We noticed that the published version of the Event6D dataset has some issues, notably repeated frames, time offsets between modalities, and what appears to be incorrect CAD model scales for some objects. We thus modified the dataset to minimize these issues and removed the ``mouse'' sequence since the annotations did not match the object's trajectory. Details are in the supplementary material.
All results reported in this paper use our improved version of the dataset, which allows for a fair comparison between methods. The changes with respect to the original dataset will be made publicly available.

\begin{figure}[t]
  \centering
  \includegraphics[width=\linewidth]{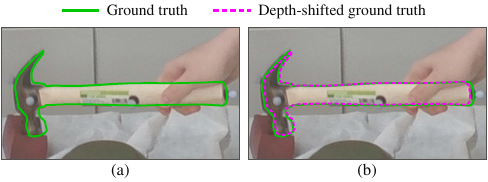}
  \caption{A depth error at the ADD-$0.1d$ threshold is nearly invisible when reprojected in 2D, yet it yields an ADD accuracy of 0, heavily penalizing passive methods that cannot rely on a depth sensor. Here, the ground-truth pose of the ``hammer'' object of the Event6D dataset~\cite{kang2026event6d} (a) is shifted away from the camera by $0.1d$, that is, 10\% of its diameter (b).}
  \label{fig:metric}
\end{figure}

\paragraph{Metrics}
Methods that rely on active depth sensors typically report the area under the accuracy--threshold curve (AUC)~\cite{xiang2018posecnn} of the average distance metrics ADD and ADD-S~\cite{hinterstoisser2012model} with a maximum threshold of $0.1d$, where $d$ is the object diameter.
Previous work on passive RGB-based methods~\cite{manhardt2018deep} has shown that this metric particularly penalizes errors in depth, which is inherently difficult to estimate with passive methods. As \cref{fig:metric} illustrates, a constant depth error of $0.1d$, which produces a barely noticeable projection error, leads to a score of 0\% with the $0.1d$ maximum threshold, thus heavily penalizing approaches that do not have access to an active depth sensor.
To alleviate this, we use an absolute maximum threshold of 0.1\,m for a more representative evaluation~\cite{xiang2018posecnn}. All poses are evaluated at 30\,Hz. %

Let $\mathbf{P}=[\mathbf{R}\,|\,\mathbf{t}]$ and $\mathbf{P}^\dagger=[\mathbf{R}^\dagger\,|\,\mathbf{t}^\dagger]$ be the estimated and
ground-truth object poses in the RGB camera frame.
ADD is the mean distance between corresponding model points, and ADD-S the mean
distance to the closest point, which is invariant to object symmetries.
We also report the translation error at the object center $\mathbf{c}$, $(\Delta x, \Delta y, \Delta z)^{\top} = (\mathbf{R}\mathbf{c}+\mathbf{t}) - (\mathbf{R}^\dagger\mathbf{c}+\mathbf{t}^\dagger)$.
The rotation error $\Delta\theta$ is the geodesic angle between the estimated and ground-truth rotations, except for objects with a
continuous symmetry about an axis $\mathbf{a}$ (\eg, ``wine glass'' and ``bowl'' in the evaluation dataset), for which only the tilt between the predicted and true axes is measured:
\begin{equation}
  \Delta\theta =
  \begin{cases}
    \arccos\!\big( (\mathbf{R}\mathbf{a})^{\top} (\mathbf{R}^\dagger\mathbf{a}) \big) & \text{if symmetric}, \\[1ex]
    \arccos\!\left(\dfrac{\operatorname{tr}\!\big(\mathbf{R}^{\top}\mathbf{R}^\dagger\big)-1}{2}\right) & \text{otherwise}.
  \end{cases}
\end{equation}
To measure robustness, we count the number of tracking failures, similar to Garon~\etal~\cite{garon2018framework}. Here, a tracking failure is defined as five consecutive frames with a $\Delta\theta$ greater than 45$^\circ$ or an ADD-S error greater than $0.3d$.

\paragraph{Baselines}
We compare our method with state-of-the-art 6-DoF pose tracking methods, including, for reference, methods that rely on active depth sensors, and methods that rely on passive sensors only. The active-sensor methods include FoundationPose~\cite{wen2024foundationpose} and Event6D~\cite{kang2026event6d}.
FoundationPose is directly implemented from the official code, while Event6D requires some slight modifications to follow the same evaluation protocol as the other methods.
These modifications reduce the number of sub-steps per frame from four to two and the refiner iterations from two to one per sub-step, yielding an effective refiner iteration budget of two, as for all of our baselines.
For the passive RGB-based approach, we compare with FoundationPose with zeroed depth channels, similar to RGBTrack~\cite{guo2025rgbtrack}.
Existing event-based trackers~\cite{glover2024edopt,kang2024direct} perform poorly on the Event6D dataset, so we report them only in the supplementary material. Instead, we build two event-based baselines on the same refiner as our method. The first baseline, ``RGBE'', replaces the depth channels of the FoundationPose refiner with the aligned event voxel grid $V$.
The second baseline, ``Cascade'', is inspired by the two-stage design of Dubeau~\etal~\cite{dubeau2020rgbde} and consists of a refiner that updates the pose from the event voxel grid $V$ alone, followed by the zeroed-depth fine-tuned FoundationPose refiner that predicts the pose from the RGB frame. Like Event6D, our event baselines and our method are trained on the EventBlender6D dataset~\cite{kang2026event6d}. For a fair comparison, we also fine-tune FoundationPose with our training protocol using RGB-D inputs (``FP$^\star$'') and RGB inputs (``FP$^\star$-RGB'').

\subsection{Evaluation}
\label{sec:exp_eval}
\begin{table*}[t]
  \centering
  \caption{Per-sequence AUC of ADD and ADD-S (max threshold 0.1\,m) on the Event6D dataset~\cite{kang2026event6d} evaluated at 30\,Hz. All methods get two refiner passes per RGB frame. FPS: runtime in RGB frames per second on an H100. $^*$We could not reproduce the runtime reported for Event6D~\cite{kang2026event6d} using their publicly available code. Active-sensor methods (left) are for reference only. \textbf{Bold}: best, \underline{underlined}: second best among passive-sensor-only methods (right).}
  \label{tab:main}
  \setlength{\tabcolsep}{2.4pt}
  \setlength{\aboverulesep}{0pt}\setlength{\belowrulesep}{0pt}
  \begin{tabular}{@{}l cc cc cc cc cc >{\columncolor{gray!12}}c>{\columncolor{gray!12}}c >{\columncolor{gray!12}}c>{\columncolor{gray!12}}c}
    \toprule
    & \multicolumn{4}{c}{\emph{Active sensors (for reference)}} & \multicolumn{10}{c}{\emph{Passive sensors only}} \\
    \cmidrule(lr){2-5} \cmidrule(l){6-15}
    Method & \multicolumn{2}{c}{FP$^\star$~\cite{wen2024foundationpose}} & \multicolumn{2}{c}{Event6D~\cite{kang2026event6d}} & \multicolumn{2}{c}{FP$^\star$-RGB~\cite{wen2024foundationpose}} & \multicolumn{2}{c}{RGBE} & \multicolumn{2}{c}{Cascade} & \multicolumn{2}{>{\columncolor{gray!12}}c}{\begin{tabular}{@{}c@{}}\textbf{\thename-E}\\\textbf{(ours)}\end{tabular}} & \multicolumn{2}{>{\columncolor{gray!12}}c}{\begin{tabular}{@{}c@{}}\textbf{\thename}\\\textbf{(ours)}\end{tabular}} \\
    Modality & \multicolumn{2}{c}{RGB + Depth} & \multicolumn{2}{c}{Event + Depth} & \multicolumn{2}{c}{RGB} & \multicolumn{2}{c}{RGB + Event} & \multicolumn{2}{c}{RGB + Event} & \multicolumn{2}{>{\columncolor{gray!12}}c}{Event} & \multicolumn{2}{>{\columncolor{gray!12}}c}{RGB + Event} \\
    \cmidrule(lr){2-3} \cmidrule(lr){4-5} \cmidrule(lr){6-7} \cmidrule(lr){8-9} \cmidrule(lr){10-11} \cmidrule(lr){12-13} \cmidrule(l){14-15}
    Metrics $\uparrow$ & ADD & ADD-S & ADD & ADD-S & ADD & ADD-S & ADD & ADD-S & ADD & ADD-S & ADD & ADD-S & ADD & ADD-S \\
    \midrule
    banana & 82.4 & 92.6 & 48.8 & 60.1 & 34.1 & 48.0 & \underline{36.0} & \underline{50.6} & 32.3 & 46.9 & 30.5 & 43.0 & \textbf{53.7} & \textbf{71.8} \\
    bowl & 46.2 & 86.8 & 38.1 & 68.8 & 17.0 & 70.5 & \underline{20.6} & 67.9 & 18.8 & 69.2 & \textbf{28.9} & \textbf{82.0} & 19.1 & \underline{76.1} \\
    cracker & 86.8 & 91.4 & 90.6 & 93.5 & 4.7 & 6.7 & 40.5 & 47.0 & 74.4 & 83.1 & \textbf{78.8} & \textbf{87.4} & \underline{77.3} & \underline{84.9} \\
    drill & 49.1 & 88.6 & 37.6 & 45.1 & 4.8 & 6.5 & \textbf{17.9} & 41.7 & 7.0 & 26.0 & \underline{14.5} & \textbf{56.8} & 10.0 & \underline{52.7} \\
    hammer & 62.8 & 78.4 & 59.2 & 63.3 & 16.8 & 21.0 & 31.1 & 46.0 & \underline{36.5} & \underline{47.0} & 33.8 & 45.0 & \textbf{53.4} & \textbf{67.6} \\
    marker & 55.3 & 63.4 & 48.7 & 61.5 & 11.1 & 15.5 & 6.6 & 23.1 & 10.6 & 24.9 & \underline{62.8} & \underline{73.4} & \textbf{69.0} & \textbf{82.9} \\
    mug & 6.2 & 11.0 & 2.9 & 5.5 & 5.6 & 6.6 & 6.9 & 8.5 & 8.7 & 16.2 & \underline{48.2} & \underline{84.6} & \textbf{79.5} & \textbf{89.8} \\
    mustard & 36.3 & 78.7 & 7.5 & 8.2 & 6.6 & 7.3 & 11.0 & 27.7 & 7.9 & 15.1 & \textbf{66.9} & \textbf{80.5} & \underline{33.8} & \underline{62.5} \\
    pitcher & 87.4 & 94.0 & 87.7 & 94.1 & 35.2 & 47.9 & 37.1 & 44.1 & \textbf{75.9} & \textbf{88.8} & \underline{72.4} & \underline{87.1} & 36.4 & 66.3 \\
    scrub & 89.1 & 95.1 & 47.2 & 49.1 & 45.7 & 55.7 & 62.3 & 76.8 & \underline{71.1} & 84.2 & \textbf{71.9} & \underline{84.3} & 70.8 & \textbf{85.8} \\
    spam & 92.0 & 95.4 & 42.1 & 54.9 & 24.6 & 26.8 & 58.2 & 77.9 & 53.1 & 67.5 & \textbf{83.7} & \textbf{89.1} & \underline{80.8} & \underline{88.4} \\
    spatula & 31.1 & 35.0 & 21.4 & 23.5 & 1.7 & 3.6 & 8.4 & 10.0 & \textbf{43.0} & \textbf{54.9} & 4.4 & 6.9 & \underline{31.6} & \underline{40.3} \\
    wine & 66.2 & 94.4 & 71.3 & 85.2 & 17.6 & 41.7 & \underline{44.1} & \underline{76.6} & 33.7 & 62.0 & 30.9 & 68.1 & \textbf{45.2} & \textbf{83.0} \\
    \midrule
    Mean & 61.6 & 77.4 & 48.5 & 56.3 & 18.1 & 27.8 & 29.0 & 44.2 & 39.1 & 54.9 & \textbf{48.0} & \underline{68.9} & \underline{47.9} & \textbf{71.3} \\
    FPS & \multicolumn{2}{c}{75.8} & \multicolumn{2}{c}{4.4$^*$} & \multicolumn{2}{c}{75.1} & \multicolumn{2}{c}{60.7} & \multicolumn{2}{c}{57.0} & \multicolumn{2}{>{\columncolor{gray!12}}c}{46.7} & \multicolumn{2}{>{\columncolor{gray!12}}c}{41.8} \\
    \bottomrule
  \end{tabular}
\end{table*}

\begin{figure}[t]
  \centering
  \includegraphics[width=\linewidth]{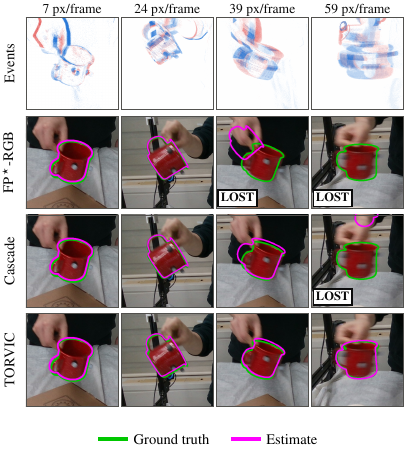}
  \caption{Events (red/blue: positive/negative polarity) and frames from the ``mug'' sequence of the Event6D dataset~\cite{kang2026event6d} at object speeds from 7 to 59\,px/frame. The ground-truth (green) and estimated (magenta) poses are compared for FP$^\star$-RGB~\cite{wen2024foundationpose}, our baseline Cascade, and our proposed method \thename. While FP$^\star$-RGB loses the object and Cascade drifts, \thename tracks accurately.}
  \label{fig:qualitative}
\end{figure}

\Cref{tab:main} reports tracking accuracy on the improved Event6D dataset (cf.~\cref{sec:exp_method}).
Among passive methods, \thename and \thename-E clearly outperform all baselines. Against the strongest one, Cascade, they gain $+$8.8/$+$8.9 ADD and $+$16.4/$+$14.0 ADD-S. The RGB-only baseline FP$^\star$-RGB reaches only 18.1 ADD, as motion blur degrades its input, while every event-based baseline improves on it, which confirms the value of the event modality.
Active-sensor methods are shown for reference only, since they rely on a depth sensor and fall outside our scope. With passive sensors only, \thename and \thename-E close the gap with Event6D at an equal refiner budget in ADD and exceed it by more than 12 points in ADD-S. A gap remains with respect to FP$^\star$, which benefits from per-pixel depth.
\Cref{fig:qualitative} illustrates the difference in performance of passive methods on a sequence, where our approach keeps tracking accurately while Cascade drifts at high speed and FP$^\star$-RGB loses the object.

\begin{figure}[t]
  \centering
  \includegraphics[width=\linewidth]{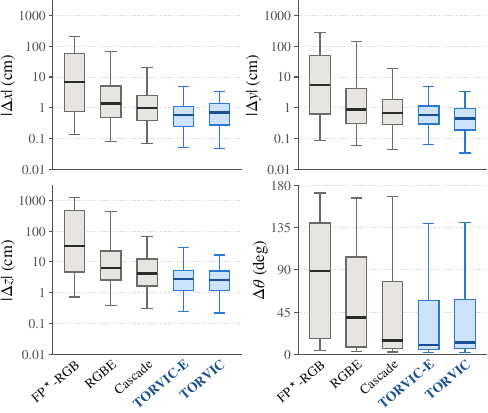}
  \caption{Per-frame pose error for passive-sensor methods on the Event6D dataset~\cite{kang2026event6d} evaluated at 30\,Hz. $|\Delta x|$, $|\Delta y|$, $|\Delta z|$: absolute translation error. $\Delta\theta$: rotation error, accounting for object symmetry. Boxes show the median and interquartile range, whiskers the 5th--95th percentiles, and outliers are not drawn.}
  \label{fig:delta_boxplot_abs}
\end{figure}

\Cref{fig:delta_boxplot_abs} shows that \thename and \thename-E have lower absolute pose errors than the evaluated passive baselines. Depth error is the dominant translation component for every method, several times larger than the lateral errors, as expected for passive sensing, where errors in depth have very little effect after projecting to 2D (\cref{fig:metric}). Against Cascade, all three translation axes improve in the same way. While the absolute median error per axis drops by only 1.2--1.7$\times$, the 95th percentiles drop by 2--6$\times$. Against the weaker baselines, the gaps are larger, as the translation medians are
$1.5$--$2.5\times$ lower than those of RGBE and $10$--$13\times$ lower than those of FP$^\star$-RGB, while
the 95th percentiles are $14$--$42\times$ and $42$--$81\times$ lower. Our methods therefore mainly avoid large translation errors.
Rotation error does not follow this pattern. Against Cascade, the median error drops by
$1.2$--$1.5\times$, similar to translation, but the 95th percentile only by $1.2\times$.
The same holds against the weaker baselines: the median drops by $3.1$--$3.9\times$
against RGBE and $7$--$9\times$ against FP$^\star$-RGB, but the 95th percentile only by
$1.2\times$. This is because, when tracking is lost, \thename and \thename-E keep the position closer to the ground truth than the baselines, but for every method, the orientation becomes nearly arbitrary.
Orientation is thus the main
remaining source of error. Finally, \thename and \thename-E have similar medians and interquartile ranges on all axes, differing mainly in the 95th percentiles of the translation axes, which are $1.4$--$1.8\times$ lower for \thename.

\begin{table}[t]
  \centering
  \caption{AUC of ADD and ADD-S (max threshold 0.1\,m) on fast vs.\ slower frames of the Event6D dataset~\cite{kang2026event6d} evaluated at 30\,Hz. \emph{Fast (top 20\%)}: frames with the highest ground-truth image speed (37.3--85.4\,px/frame); \emph{Other frames}: the rest. All methods get two refiner passes per RGB frame. Active-sensor methods are for reference only. \textbf{Bold}: best among passive-sensor methods.}
  \label{tab:speed_split}
  \setlength{\tabcolsep}{4pt}
  \begin{tabular}{@{}l cc cc}
    \toprule
    & \multicolumn{2}{c}{Fast (top 20\%)} & \multicolumn{2}{c}{Other frames} \\
    \cmidrule(lr){2-3} \cmidrule(lr){4-5}
    Method & ADD$_\uparrow$ & ADD-S$_\uparrow$ & ADD$_\uparrow$ & ADD-S$_\uparrow$ \\
    \midrule
    \multicolumn{5}{@{}l}{\textit{Active sensors}} \\
    FP$^\star$~\cite{wen2024foundationpose} & 54.5 & 72.0 & 63.4 & 78.8 \\
    Event6D~\cite{kang2026event6d} & 35.7 & 41.7 & 51.7 & 59.9 \\
    \midrule
    \multicolumn{5}{@{}l}{\textit{Passive sensors only}} \\
    FP$^\star$-RGB~\cite{wen2024foundationpose} & 9.3 & 13.9 & 20.3 & 31.3 \\
    RGBE & 21.5 & 38.8 & 31.0 & 45.6 \\
    Cascade & 28.7 & 42.6 & 41.8 & 58.0 \\
    \rowcolor{gray!12}
    \thename-E (ours) & \textbf{54.4} & \textbf{76.1} & 46.4 & 67.1 \\
    \rowcolor{gray!12}
    \thename (ours) & 52.4 & 73.8 & \textbf{46.9} & \textbf{70.8} \\
    \bottomrule
  \end{tabular}
\end{table}

\Cref{tab:speed_split} separates the fast frames, defined as the top 20\% by ground-truth image speed computed after projecting onto the RGB image plane (37.3 to 85.4\,px/frame), from the remaining 80\%.
Methods that depend on RGB frames tend to lose accuracy as speed increases. In ADD, FP$^\star$-RGB drops by 11.0 points, Cascade by 13.1, and RGBE by 9.5. Active-sensor baselines show the same trend: Event6D drops by 16.0 while FP$^\star$ drops by 8.9.
\thename and \thename-E behave differently: they \emph{improve} on the fast frames by $+$5.5 and $+$8.0, respectively. We attribute this to the higher event density at high speed, which gives sharper blur-free reconstructed frames. This is consistent with the larger gain of \thename-E, which never sees the blurred RGB frames, and which is the best passive method on the fast frames. On the fast frames, \thename and \thename-E exceed Cascade by 23.7 and 25.7 ADD points and Event6D by 16.7 and 18.7 points with passive sensors only.
Compared to FP$^\star$, \thename is 2.1 points lower in ADD and 1.8 higher in ADD-S, while \thename-E matches it in ADD and exceeds it in ADD-S. On the rest of the dataset, our methods lead the passive baselines, but by a smaller margin, which indicates that the advantage of our approach is concentrated on fast motion.

\begin{table}[t]
  \centering
  \caption{Tracking failure count and AUC of ADD and ADD-S (max threshold 0.1\,m) with resets on the Event6D dataset~\cite{kang2026event6d} evaluated at 30\,Hz. Failures are defined in \cref{sec:exp_method}. All methods get two refiner passes per RGB frame. Active-sensor methods are for reference only. \textbf{Bold}: best among passive-sensor methods.}
  \label{tab:failures}
  \setlength{\tabcolsep}{4pt}
  \begin{tabular}{@{}l c cc}
    \toprule
    Method & Failures$_\downarrow$ & ADD$_\uparrow$ & ADD-S$_\uparrow$ \\
    \midrule
    \multicolumn{4}{@{}l}{\textit{Active sensors}} \\
    FP$^\star$~\cite{wen2024foundationpose} & 26 & 80.0 & 91.2 \\
    Event6D~\cite{kang2026event6d} & 59 & 75.8 & 86.7 \\
    \midrule
    \multicolumn{4}{@{}l}{\textit{Passive sensors only}} \\
    FP$^\star$-RGB~\cite{wen2024foundationpose} & 126 & 51.2 & 68.0 \\
    RGBE & 91 & 53.7 & 70.8 \\
    Cascade & 78 & 55.7 & 72.7 \\
    \rowcolor{gray!12}
    \thename-E (ours) & 52 & 59.9 & 77.2 \\
    \rowcolor{gray!12}
    \thename (ours) & \textbf{34} & \textbf{60.4} & \textbf{78.9} \\
    \bottomrule
  \end{tabular}
\end{table}

\Cref{tab:failures} measures the robustness of pose trackers. A failure is counted when the object's pose is lost for five consecutive frames (\cref{sec:exp_method}), after which tracking is reset to the ground-truth pose. The passive baselines fail often: FP$^\star$-RGB loses the object 126 times, RGBE 91 times, and Cascade 78 times.
\thename-E and \thename reduce failures further, with 33\% and 56\% fewer failures than Cascade and 59\% and 73\% fewer than FP$^\star$-RGB. The same ordering holds for the AUC with resets, which indicates that our methods are more robust and also more accurate between failures.
Compared to Event6D, \thename has 25 fewer failures and \thename-E has 7 fewer. Only FP$^\star$ is more robust, with 26 failures, 8 fewer than \thename. The AUC with resets of active-sensor methods remains ahead of our methods, as once the pose is reset, depth sensors keep predictions close to the ground truth.
\thename has substantially fewer failures than \thename-E, while their AUCs with resets are similar. This indicates that the RGB frames mainly add robustness rather than accuracy.

\subsection{Ablations}
\label{sec:ablation}

\begin{table}[t]
  \centering
  \caption{Ablation of event integration and scale-cue adjustment. AUC of ADD and ADD-S (max threshold 0.1\,m), median absolute error along each axis ($|\Delta x|$, $|\Delta y|$, $|\Delta z|$, in cm), and rotation error ($\Delta \theta$, in degrees) on the Event6D dataset~\cite{kang2026event6d} evaluated at 30\,Hz. Variant \emph{hybrid}: RGB frames and E2VID frames in between; \emph{e2vid}: E2VID frames only; \emph{+e}: event voxel grid fused into the refiner input; \emph{+sc}: scale-cue adjustment. All methods get two refiner passes per RGB frame. \textbf{Bold}: best per modality group.}
  \label{tab:ablation}
  \setlength{\tabcolsep}{3pt}
  \begin{adjustbox}{clip}%
  \begin{tabular}{l c cc cccc}
  \toprule
  & & \multicolumn{2}{c}{AUC$_\uparrow$} & \multicolumn{4}{c}{Error$_\downarrow$} \\
  \cmidrule(lr){3-4} \cmidrule(lr){5-8}
  Variant & sc & ADD & ADD-S & $|\Delta x|$ & $|\Delta y|$ & $|\Delta z|$ & $\Delta \theta$ \\
  \midrule
  \multicolumn{8}{l}{\textit{RGB only (no events)}} \\
  \multirow{2}{*}{rgb}      & --         & 25.1 & 36.1 & 3.0 & 2.8 & 14.7 & \textbf{61.2} \\
                            & +sc        & \textbf{26.0} & \textbf{38.5} & \textbf{2.3} & \textbf{1.7} & \textbf{8.6} & 76.5 \\
  \midrule
  \multicolumn{8}{l}{\textit{Combination of RGB and events}} \\
  \multirow{2}{*}{rgb+e}    & --         & 29.0 & 44.2 & 1.4 & 0.9 & 6.5 & 39.0 \\
                            & +sc        & 33.1 & 53.8 & 1.1 & 0.7 & 4.2 & 35.7 \\ \addlinespace[2pt]
  \multirow{2}{*}{hybrid}   & --         & 29.4 & 40.9 & 1.6 & 1.1 & 8.2 & 47.3 \\
                            & +sc        & 32.5 & 48.1 & 1.4 & 0.9 & 5.2 & 37.4 \\ \addlinespace[2pt]
  \cellcolor{gray!12}       & --         & 43.7 & 64.6 & 0.8 & 0.5 & 3.2 & 13.1 \\
  \rowcolor{gray!12}
  \multirow{-2}{*}{hybrid+e} & +sc        & \textbf{47.9} & \textbf{71.3} & \textbf{0.7} & \textbf{0.4} & \textbf{2.6} & \textbf{12.6} \\
  \midrule
  \multicolumn{8}{l}{\textit{Events only (no RGB frames)}} \\
  \multirow{2}{*}{e2vid}    & --         & 40.9 & 54.7 & 0.8 & 0.7 & 3.9 & 12.2 \\
                            & +sc        & 41.7 & 63.0 & 0.7 & 0.7 & 3.0 & 12.9 \\ \addlinespace[2pt]
  \cellcolor{gray!12}       & --         & 47.7 & 68.0 & \textbf{0.6} & \textbf{0.6} & 3.0 & \textbf{9.7} \\
  \rowcolor{gray!12}
  \multirow{-2}{*}{e2vid+e} & +sc        & \textbf{48.0} & \textbf{68.9} & \textbf{0.6} & \textbf{0.6} & \textbf{2.7} & 10.0 \\
  \bottomrule
\end{tabular}
  \end{adjustbox}
\end{table}

\paragraph{Method variants}
To evaluate the effect of each component of our method, we implement several variants of the refiner.
We name each variant by its base input stream followed by optional modifiers. The \emph{rgb} base uses only RGB frames,
the \emph{hybrid} base adds intermediate E2VID~\cite{rebecq2019e2vid} frames, and the \emph{e2vid} base uses only E2VID frames at the same timestamps as the hybrid base.
The modifier \emph{+e} fuses the event voxel grid, built from the events since the previous input frame, into the refiner's non-image channels (otherwise zeroed),
while \emph{+sc} applies the scale-cue adjustment at every RGB frame (at the same timestamps for \emph{e2vid}). Using this naming scheme, our full method is \emph{hybrid+e+sc}, its event-only counterpart is \emph{e2vid+e+sc}, and the ablation variants are \emph{rgb+sc}, \emph{rgb+e+sc}, \emph{hybrid+sc}, and \emph{e2vid+sc}.
\Cref{tab:ablation} provides a full ablation of each component to isolate its effect. The \emph{rgb} variant, without the scale-cue adjustment, already outperforms FP$^\star$-RGB (25.1/36.1 vs.\ 18.1/27.8 for ADD/ADD-S) thanks to its separate encoders, with the same training protocol.

\paragraph{Event integration}
Individually, \emph{+e} and \emph{hybrid} give modest AUC gains over \emph{rgb} (\emph{+e}: $+$3.9/$+$8.1, \emph{hybrid}: $+$4.3/$+$4.8) while decreasing the decomposed errors substantially, especially along $z$ and in rotation. Once combined, \emph{hybrid+e} improves the AUCs by $+$18.6/$+$28.5, far more than the sum of the two individual gains ($+$8.2/$+$12.9), and reduces the rotation error to $13.1^\circ$. This is most likely because the combined model learns to rely on the events when the frame is unreliable, either because of motion blur for RGB or because of washed-out reconstructed frames, which it cannot learn from either component alone.
Without \emph{+e}, replacing the RGB frames with E2VID frames (\emph{e2vid}) is much better than adding E2VID frames between RGB frames, as shown by the higher AUCs and lower errors of \emph{e2vid}. Motion-blurred RGB frames therefore degrade the refiner unless the events are available to compensate for them. Even with \emph{+e}, \emph{e2vid+e} remains slightly ahead of \emph{hybrid+e} before the scale cue is applied (47.7/68.0 vs.\ 43.7/64.6). Finally, the benefit of \emph{+e} is smaller for \emph{e2vid} ($+$6.8/$+$13.3) than for \emph{hybrid} ($+$14.3/$+$23.7). This may be because the model only sees motion-blur-free E2VID frames and learns to predict the pose from clear but washed-out inputs.

\paragraph{Scale cue}
The use of \emph{+sc} decreases $|\Delta z|$ and increases the AUCs for all variants that use RGB frames together with events (ADD-S: $+$9.6 for \emph{rgb+e}, $+$7.2 for \emph{hybrid}, $+$6.7 for \emph{hybrid+e}), which shows that the depth drift is reduced by the scale-cue adjustment. For the RGB-only variant, the gain is small ($+$0.9 ADD), and the rotation error increases from $61.2^\circ$ to $76.5^\circ$. This is expected, as the rotation is already lost at this point, so correcting the scale cannot help.
The effect is also weaker in the event-only variants. $|\Delta z|$ does decrease (by 0.9\,cm for \emph{e2vid} and 0.3\,cm for \emph{e2vid+e}), but the ADD gains are marginal ($+$0.8 and $+$0.3), and $\Delta\theta$ slightly increases ($+0.7^\circ$ and $+0.3^\circ$). We attribute this to less accurate masks: the off-the-shelf segmenter EfficientTAM~\cite{xiong2025efficienttam} was trained on real images, not on reconstructed frames, and this domain gap degrades the adjustment.

\section{Discussion}

We show that combining an event camera with a conventional RGB camera is enough to track novel fast-moving objects without active sensors or stereo triangulation. Direct event fusion, frame reconstruction, and a continuous segmentation-based scale cue address the two failure modes of passive trackers, motion blur and depth drift, and the gains are largest at high speed, where \thename competes with methods that use depth.
The same refiner can also run without any RGB stream, as in \thename-E, which suggests that event-based reconstructions can replace RGB frames.

\paragraph{Limitations} Even so, methods with active sensors remain ahead of ours on slower motion. Our evaluation is limited to a single real RGB-event dataset, as few others exist (\cref{sec:relatedwork}). The scale cue also depends on the quality of the segmentation mask: blur, occlusion, or segmentation errors can bias the correction, which the 2\% clamp bounds but does not prevent, and this is worse on reconstructed frames, where the segmenter faces a domain gap. Finally, the homography used to align the two cameras relies on the estimated depth, so tracking errors increase the misalignment of the inputs.

Nevertheless, given that our approach relies only on passive sensors, we expect it to be practical in settings where active sensors are prohibitive. Beyond the components studied here, we hope this work motivates event-based recovery strategies and more real RGB-event benchmarks.

\newpage
\section*{LLM Usage Statement}
We used Claude (Anthropic) in the following parts of this work. The authors reviewed everything it produced and take full responsibility for the content of this paper.
\begin{itemize}
  \item \textbf{Related work:} searching and organizing relevant literature. The authors checked cited work against its source.
  \item \textbf{References:} formatting citations and BibTeX entries. The authors checked venues and bibliographic details by hand.
  \item \textbf{Figures:} writing plotting scripts for figures. The plotted values come from our experimental results. The LLM did not generate or change any data.
  \item \textbf{Experiments:} helping write and run experiment code, such as data processing and evaluation scripts. The authors designed the method and the experimental protocol, reviewed the code, and confirmed all reported results.
  \item \textbf{Writing:} giving reviewer-style feedback on drafts. It was also used to suggest edits for grammar and clarity, which the authors reviewed before including.
\end{itemize}
The LLM was not used to come up with the research idea or to design the method.

\section*{Acknowledgments}
This research was supported by NSERC grant RGPIN 2020-04799, NSERC and FRQ-NT MS scholarships to Jonathan Roussel. Compute support was provided by Digital Research Alliance of Canada (RRG 5299).

{
    \small
    \bibliographystyle{ieeenat_fullname}
    \bibliography{main,supp}
}

\clearpage
\setcounter{section}{0}
\setcounter{figure}{0}
\setcounter{table}{0}
\setcounter{equation}{0}
\renewcommand{\thesection}{S\arabic{section}}
\renewcommand{\thefigure}{S\arabic{figure}}
\renewcommand{\thetable}{S\arabic{table}}
\renewcommand{\theequation}{S\arabic{equation}}
\renewcommand{\theHsection}{S\arabic{section}}
\renewcommand{\theHfigure}{S\arabic{figure}}
\renewcommand{\theHtable}{S\arabic{table}}
\renewcommand{\theHequation}{S\arabic{equation}}
\maketitlesupplementary

Sections, figures, and tables of this supplementary material are numbered with the prefix S (\eg, \cref{tab:training}). References without this prefix (\eg, \cref{tab:main}) point to the main paper.
This supplementary material is organized as follows:\par
\begin{itemize}[topsep=2pt, itemsep=2pt, leftmargin=1.2em, before=\raggedright]
  \item \textbf{\Cref{sec:supp_impl}:} implementation details of the event processing, the scale cue, and the training (\cref{tab:training}).
  \item \textbf{\Cref{sec:supp_alignment}:} misalignment caused by parallax when warping the events into the RGB view (\cref{fig:parallax}).
  \item \textbf{\Cref{sec:supp_timeline}:} runtime timeline of one RGB interval of \thename (\cref{fig:timeline}).
  \item \textbf{\Cref{sec:supp_dataset}:} our corrections to the Event6D dataset (\cref{tab:event6d_fixes,fig:fixed_dataset,fig:excluded_sequences}) and results on the dataset as released (\cref{tab:shipped}).
  \item \textbf{\Cref{sec:supp_baselines}:} details of the baselines, our fix to the initialization of the Event6D code (\cref{fig:seedbug}), and a comparison with the classical event-based trackers EDOPT and BIAM (\cref{tab:supp_evtrack,tab:supp_evtrack_reset}).
  \item \textbf{\Cref{sec:supp_01d}:} results with the $0.1d$ threshold (\cref{tab:auc_0p1d_all,tab:auc_0p1d_fast}).
  \item \textbf{\Cref{sec:supp_scalecue}:} scale-cue analysis with an oracle silhouette and different clamps (\cref{tab:supp_clamp}).
  \item \textbf{\Cref{sec:supp_qual}:} qualitative results (\cref{fig:qualitative_multi}) and videos on our \projectpage.
\end{itemize}

\section{Implementation details}
\label{sec:supp_impl}

\paragraph{Event processing}
The events between two RGB frames are split into two windows of 16.7\,ms, one per sub-step (\ie, per 60\,Hz pose update), each converted into a 5-bin voxel grid~\cite{zhu2019unsupervised}. E2VID~\cite{rebecq2019e2vid} reconstructs a $640{\times}360$ frame from the voxel grid after z-score normalization over its non-zero cells.
For \thename, the voxel grid and the E2VID frame are then warped to the RGB view (\cref{sec:supp_alignment}). \thename-E uses no RGB frame, so it runs entirely in the event camera's view and needs no warp.
The refiner receives a crop of the voxel grid, normalized in the same way.

\paragraph{Scale cue}
EfficientTAM-Ti~\cite{xiong2025efficienttam} runs at the RGB timestamps (30\,Hz), on the full $1280{\times}720$ RGB frame for \thename and on the $640{\times}360$ E2VID frame for \thename-E. It is prompted with the mask rendered at the ground-truth initial pose $\mathbf{P}_0$, and is re-prompted only after a failure reset (\cref{tab:failures}). In the evaluation without resets (\cref{tab:main}), it is therefore prompted only once per sequence. The areas $|M|$ and $|S|$ are counted in pixels of the full, uncropped frame that is segmented. If either is below 50 pixels, the scale-cue adjustment is skipped for that frame. This safeguard is never triggered on the Event6D dataset~\cite{kang2026event6d}.

\paragraph{Training}
Each variant is a separate model trained with the recipe of \cref{tab:training}. The whole network is fine-tuned from the FoundationPose~\cite{wen2024foundationpose} refiner weights, with BatchNorm frozen. The RGB-event encoder starts as a copy of the RGB-D encoder: the weights of the RGB input channels of its first convolution are kept, and those of the five voxel channels are zero-initialized. The RGB crop is replaced by its E2VID reconstruction with probability $p = 0$, $0.5$, or $1$ for the \emph{rgb}, \emph{hybrid} (including \thename), and \emph{e2vid} (including \thename-E) variants, matching their test-time inputs. Otherwise, synthetic motion blur is applied to it. The training set contains 20{,}706 windows from the easy variant of EventBlender6D~\cite{kang2026event6d} over 917 GSO~\cite{downs2022google} objects, resampled so that the per-window lateral object motion matches that of one sub-step on the Event6D dataset. Besides the 14 evaluation sequences, the Event6D dataset includes training sequences of the same objects, which are disjoint from the evaluation sequences. We use only the ground-truth poses of these training sequences, and only to measure this motion distribution. None of their images, events, or meshes are used in training.

\begin{table}[t]
  \centering
  \caption{Training settings of all refiner variants and learned baselines, where $d$ is the object diameter, $U$ is a uniform distribution, and $p$ is the probability of replacing the RGB crop with its E2VID reconstruction.}
  \label{tab:training}
  \setlength{\tabcolsep}{4pt}
  \begin{tabular}{@{}l c >{\raggedright\arraybackslash}p{0.5\linewidth}@{}}
    \toprule
    \multicolumn{3}{@{}l}{\textit{Optimization}} \\
    Optimizer & \multicolumn{2}{l@{}}{Adam, no weight decay} \\
    Learning rate & \multicolumn{2}{l@{}}{$5\times10^{-5}$, cosine decay to $5\times10^{-7}$} \\
    Warm-up & \multicolumn{2}{l@{}}{Linear, first 5\% of steps} \\
    Epochs & \multicolumn{2}{l@{}}{20} \\
    Batch size & \multicolumn{2}{l@{}}{16 windows of a single object} \\
    Loss weights & \multicolumn{2}{l@{}}{$\lambda_t = 2/d$, $\lambda_r = 1$} \\
    Training time & \multicolumn{2}{>{\raggedright\arraybackslash}p{0.6\linewidth}@{}}{About 2\,h on a MIG slice (2g.20gb) of one H100} \\
    \midrule
    \textit{Augmentation} & \textit{Prob.} & \textit{Parameters} \\
    Pose perturbation & 1 & Rotation up to $10^\circ$, translation $U(-0.1d, 0.1d)$ per axis \\
    E2VID replacement & $p$ & 0 (\emph{rgb}), 0.5 (\emph{hybrid}), 1 (\emph{e2vid}) \\
    Motion blur & $1-p$ & Exposure $U(4, 15)$\,ms, blurred up to 96\,px \\
    Color jitter & 1 & Brightness, contrast, saturation $\times\,U(0.8, 1.2)$ \\
    Gaussian blur & 0.3 & $5{\times}5$, $\sigma = 1$, per batch \\
    Random erasing & 0.3 & 10--15\% of the crop, same region in image and voxel grid \\
    \bottomrule
  \end{tabular}
\end{table}

\section{RGB-event alignment}
\label{sec:supp_alignment}

\begin{figure}[t]
  \centering
  \includegraphics[width=\linewidth]{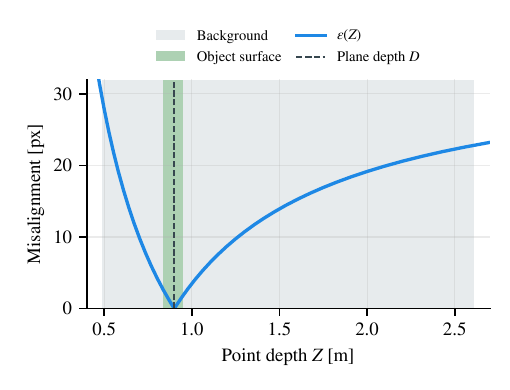}
  \caption{Parallax misalignment $\varepsilon(Z)$ of a point at depth $Z$ when events are warped into the RGB view with the homography induced by a plane at depth $D$ (dashed), for the Event6D dataset~\cite{kang2026event6d}. The shaded areas show the depth range of the object's visible surface (green) and of the background (gray).}
  \label{fig:parallax}
\end{figure}

The Event6D dataset~\cite{kang2026event6d} is recorded with separate RGB and event cameras, so without depth the two cannot be aligned exactly per pixel. We warp the event voxel grid and the E2VID frame into the RGB view with the homography induced by a plane perpendicular to the RGB camera's optical axis at the object's last estimated depth, which is exact only for points on that plane. If the sensors are approximated as two parallel cameras separated by a baseline $b$, a point at depth $Z$ is displaced by
\begin{equation}
  \varepsilon(Z) = f\,b\,\left\lvert \frac{1}{Z} - \frac{1}{D} \right\rvert,
\end{equation}
where $f$ is the focal length of the RGB camera, so that $\varepsilon$ is in RGB pixels, and $D$ is the depth of the plane. For the Event6D dataset, $f = 903$\,px and $b = 34.7$\,mm. For this analysis, we set $D$ to the mean object depth of the evaluation dataset, $D = 0.90$\,m (\cref{fig:parallax}).

Over the average depth extent of the visible object surface, from 6.2\,cm in front of to 4.9\,cm behind the plane, the misalignment stays between 1.8 and 2.6\,px. Over the background, from 0.49\,m to 2.61\,m, it is much larger: 29\,px at the near end and 23\,px at the far end.

This has little effect in practice. The refiner only sees a crop around the object, which removes most of the far background. As the cameras are static, the background left in the crop produces few events, and the other main moving element is the hand holding the object, which is close to the object's depth.

Because the plane is placed at the estimated depth rather than the true depth, a tracking error along the optical axis adds misalignment. For a point at the mean object depth, the median depth error of \thename (2.6\,cm, \cref{tab:ablation}) gives about 1\,px, and a 10\,cm error gives 3.5--4.4\,px. The approximate alignment therefore stays accurate for typical tracking errors, but degrades substantially once tracking has already failed.

\section{Pipeline timeline}
\label{sec:supp_timeline}
\begin{figure}[t]
    \centering
    \includegraphics[width=\linewidth]{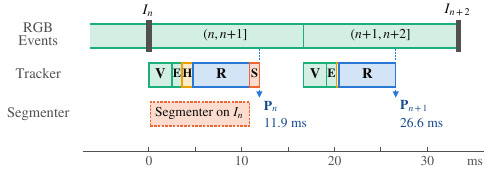}
    \caption{Runtime of one RGB interval of \thename on an H100. Each half-interval event window is voxelized (\textbf{V}) and fed to E2VID (\textbf{E}); the homography (\textbf{H}) maps both onto the RGB
  view (\cref{sec:supp_alignment}); the refiner (\textbf{R}) runs once per sub-step and the scale-cue adjustment (\textbf{S}) follows the RGB
  step. The segmenter runs concurrently on a second CUDA stream from the moment $I_n$ is available. Stage widths are
  measured means. The total is 23.9\,ms of computation per RGB frame (41.8\,FPS, \cref{tab:main}).}
    \label{fig:timeline}
\end{figure}

\Cref{fig:timeline} shows how one RGB interval is scheduled for \thename. As in \cref{fig:overview}, indices count the 60\,Hz pose updates, so the RGB frame after $I_n$ is $I_{n+2}$. The first sub-step starts when $I_n$ arrives and uses the events of $(n{-}1, n]$. At this sub-step, E2VID only advances its recurrent state. The pose $\mathbf{P}_n$ is available 11.9\,ms after $I_n$. The second sub-step waits for its event window $(n, n{+}1]$ to close and outputs $\mathbf{P}_{n+1}$ 9.9\,ms later (26.6\,ms after $I_n$). The segmenter runs on a second CUDA stream from the moment $I_n$ is available, so its mask is almost always ready when the scale-cue adjustment starts (the tracker waits 0.1\,ms on average).

\section{Event6D dataset corrections}
\label{sec:supp_dataset}
\begin{figure}[t]
    \centering
    \includegraphics[width=\linewidth]{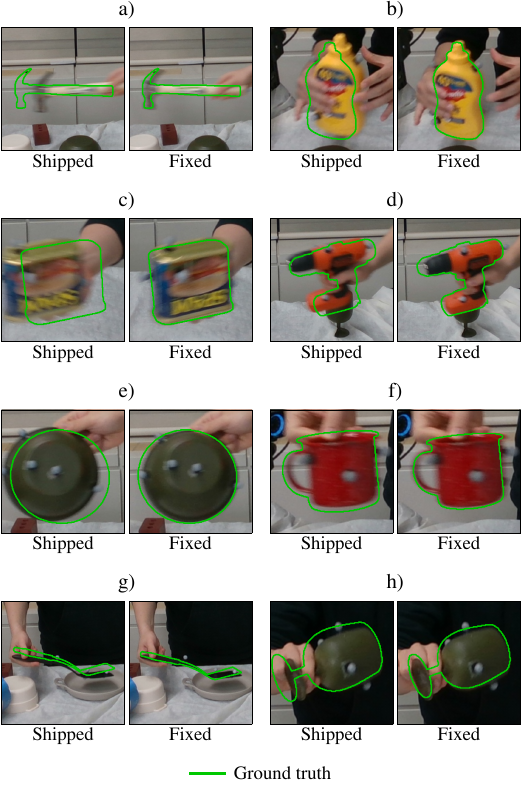}
    \caption{Examples of corrected frames from the Event6D dataset~\cite{kang2026event6d}, as released (``Shipped'') and corrected (``Fixed''), with the contour of the unchanged ground-truth pose (green). Timing: (a) hammer, frame 381; (b) mustard, frame 278; (c) spam, frame 288; (d) drill, frame 382; (e) bowl, frame 222. Mesh: (f) mug, frame 255; (g) spatula, frame 216; (h) wine, frame 262.}
    \label{fig:fixed_dataset}
\end{figure}

\begin{figure}[t]
    \centering
    \includegraphics[width=\linewidth]{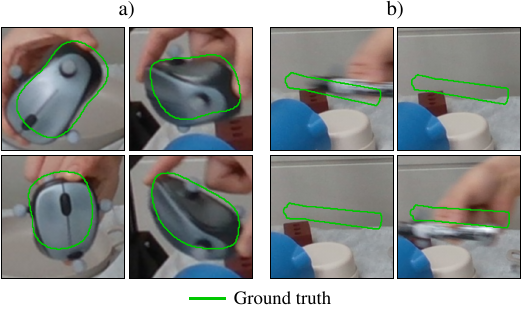}
    \caption{Frames of the Event6D dataset~\cite{kang2026event6d} excluded from scoring. (a) ``mouse'', frames 176, 251, 266, and 324: the ground truth is offset from the object throughout, so the sequence is removed. (b) ``marker'', frames 268, 271, 274, and 277: over frames 268--278, the ground truth drifts slowly (about 4\,px per frame) instead of following the marker, which is carried away and back, so these frames are excluded from scoring.}
    \label{fig:excluded_sequences}
\end{figure}

We identified several issues in the Event6D dataset~\cite{kang2026event6d}, which fall into three groups: \emph{timing}, \emph{mesh}, and \emph{annotation}. Timing issues are repeated RGB frames and a one-frame offset between the RGB stream and the ground-truth poses. Mesh issues are CAD models with what appears to be an incorrect scale or offset. Each mesh is corrected with one global scale and/or offset in its own object frame, with the ground-truth poses fixed. This correction is fitted on half of the frames, by aligning the rendered outline with the color and depth edges, and checked on the remaining frames. Annotation issues are ground-truth poses that are misaligned with the object throughout a sequence or temporarily stop following it. The ground-truth poses themselves are never modified. The corrections only change which RGB image is paired with each pose, the object mesh, or which frames are scored.  \Cref{tab:event6d_fixes} lists each affected sequence, its problem, and its correction. \Cref{fig:fixed_dataset} compares frames as released and corrected, and \cref{fig:excluded_sequences} shows frames from the excluded sequence and frame range. See our \projectpage for a script that applies these corrections to the released data. Some misalignment remains in the corrected dataset (\eg, ``banana'' and ``scrub''). It was left unchanged because it varies along the sequences, and we found no constant per-sequence correction that removes it without modifying the annotations themselves. We attribute it to limited annotation accuracy.

To verify that our corrections do not favor our method, we rerun every method of \cref{tab:main} on the dataset as released. \Cref{tab:shipped} reports the AUC of ADD and ADD-S over all frames and the number of failures on the corrected dataset, on the dataset as released, and on the dataset as released without the ``mouse'' sequence. Every method scores lower on the dataset as released, except \thename-E on ADD ($+$0.7, or $+$0.8 without ``mouse''). That gain comes from a single sequence, ``spatula'', where \thename-E loses the object early in the corrected sequence but not in the released one. Its ADD-S still drops, and its failures rise from 52 to 68. On the dataset as released, \thename-E also reaches a higher AUC than \thename, likely because \thename-E never sees RGB frames, so the \emph{timing} issues of \cref{tab:event6d_fixes} do not affect it. \thename still has fewer failures (60 vs.\ 68). The ranking of the baselines is unchanged, and our methods still lead the passive baselines in accuracy and robustness on the dataset as released.

\begin{table*}[t]
\centering
\caption{Problems in the test set of the Event6D dataset~\cite{kang2026event6d} that our evaluation corrects or excludes, and how they are handled. \emph{GT} stands for ground truth. ``Ahead'' and ``lag'' are by one RGB frame (33\,ms) relative to the GT pose and depth, unless stated otherwise. Scales are about the bounding-box center, and offsets are in the object frame. \emph{Affected} is the number of frames whose RGB image, mesh, or scoring changes, out of all frames in the sequence's test range (the per-sequence subset of frames used for evaluation, identical to that of Event6D).}
\label{tab:event6d_fixes}
\setlength{\tabcolsep}{5pt}
\begin{tabular}{@{}l >{\raggedright\arraybackslash}p{0.39\textwidth} >{\raggedright\arraybackslash}p{0.34\textwidth} r@{}}
\toprule
Sequence & Problem & Correction & Affected \\
\midrule
\multicolumn{4}{@{}l}{\textit{Timing}} \\
hammer & Image 365 is a byte-identical repeat of 364; all later images lag. & Repeat dropped: frames 365--440 take the next image. & 48/246 \\ \addlinespace[2pt]
mustard & Image 252 repeats 251; all later images lag. & Repeat dropped: frames 252--345 take the next image. & 69/196 \\ \addlinespace[2pt]
spam & The RGB stream starts ahead; the repeat at 299 brings it back in step. & Repeat dropped: frames 1--299 take the previous image. & 81/204 \\ \addlinespace[2pt]
drill & The RGB stream starts ahead; the repeat at 511 brings it back in step. & Repeat dropped: frames 1--511 take the previous image. & 314/431 \\ \addlinespace[2pt]
bowl & The RGB stream starts ahead until the repeat at 300; image 418 is a copy of 417 in place of the real frame. & Repeat dropped: frames 1--300 take the previous image; frame 418 takes image 419. & 139/261 \\
\midrule
\multicolumn{4}{@{}l}{\textit{Mesh}} \\
mug & Mesh appears about 7\% larger than the real mug. & Scale $0.932$ ($125\times86\times99 \to 117\times80\times92$\,mm). & 347/347 \\ \addlinespace[2pt]
spatula & Mesh appears displaced from the real object by a constant 12.8\,mm. & Offset $(12.3, -3.6, -0.2)$\,mm. & 263/263 \\ \addlinespace[2pt]
wine & Mesh appears about 7\% too large and shifted along the glass axis. & Scale $0.930$ and offset $(2.9, 9.7, -0.7)$\,mm. & 137/137 \\
\midrule
\multicolumn{4}{@{}l}{\textit{Annotation}} \\
mouse & GT offset by about 12\,mm and RGB stream about two thirds of a frame ahead; no single correction aligns both the RGB and event views. & Sequence removed. & 192/192 \\ \addlinespace[2pt]
marker & Over frames 268--278, the GT drifts slowly (about 4\,px per frame) instead of following the marker, which is carried away and back. & Frames 268--278 tracked but excluded from every metric. & 11/146 \\
\bottomrule
\end{tabular}
\end{table*}

\begin{table*}[t]
  \centering
  \caption{Results on the Event6D dataset~\cite{kang2026event6d} as released, without our corrections. AUC of ADD and ADD-S (max threshold 0.1\,m, without resets, computed as in the \emph{Mean} row of \cref{tab:main}) and tracking failure count (as in \cref{tab:failures}), evaluated at 30\,Hz. \emph{Corrected}: the dataset used in the paper. \emph{As released}: the original Event6D dataset, with and without the ``mouse'' sequence. Every method runs with the same weights and settings as in \cref{tab:main} and gets two refiner passes per RGB frame. Active-sensor methods are for reference only. \textbf{Bold}: best among passive-sensor methods.}
  \label{tab:shipped}
  \setlength{\tabcolsep}{5pt}
  \begin{tabular}{l ccc ccc ccc}
    \toprule
    & \multicolumn{3}{c}{\begin{tabular}[b]{@{}c@{}}Corrected\\(13 seq.)\end{tabular}} & \multicolumn{3}{c}{\begin{tabular}[b]{@{}c@{}}As released\\(14 seq.)\end{tabular}} & \multicolumn{3}{c}{\begin{tabular}[b]{@{}c@{}}As released w/o ``mouse''\\(13 seq.)\end{tabular}} \\
    \cmidrule(lr){2-4} \cmidrule(lr){5-7} \cmidrule(l){8-10}
    Method & ADD$_\uparrow$ & ADD-S$_\uparrow$ & Failures$_\downarrow$ & ADD$_\uparrow$ & ADD-S$_\uparrow$ & Failures$_\downarrow$ & ADD$_\uparrow$ & ADD-S$_\uparrow$ & Failures$_\downarrow$ \\
    \midrule
    \multicolumn{10}{@{}l}{\textit{Active sensors}} \\
    FP$^\star$~\cite{wen2024foundationpose} & 61.6 & 77.4 & 26 & 60.8 & 74.2 & 40 & 61.0 & 73.5 & 30 \\
    Event6D~\cite{kang2026event6d} & 48.5 & 56.3 & 59 & 46.6 & 54.9 & 68 & 47.4 & 56.0 & 60 \\
    \midrule
    \multicolumn{10}{@{}l}{\textit{Passive sensors only}} \\
    FP$^\star$-RGB~\cite{wen2024foundationpose} & 18.1 & 27.8 & 126 & 17.2 & 27.1 & 153 & 17.0 & 27.1 & 137 \\
    RGBE & 29.0 & 44.2 & 91 & 25.6 & 40.1 & 119 & 26.3 & 41.0 & 101 \\
    Cascade & 39.1 & 54.9 & 78 & 37.1 & 50.6 & 107 & 37.9 & 51.2 & 91 \\
    \rowcolor{gray!12}
    \thename-E (ours) & \textbf{48.0} & 68.9 & 52 & \textbf{48.7} & \textbf{68.2} & 68 & \textbf{48.8} & \textbf{68.3} & 63 \\
    \rowcolor{gray!12}
    \thename (ours) & 47.9 & \textbf{71.3} & \textbf{34} & 44.9 & 67.4 & \textbf{60} & 45.2 & 67.8 & \textbf{49} \\
    \bottomrule
  \end{tabular}
\end{table*}

\section{Baseline details}
\label{sec:supp_baselines}

All methods start from the ground-truth pose on the first frame, are scored at 30\,Hz, and get two refiner passes per RGB frame. Overall AUCs, such as the \emph{Mean} row of \cref{tab:main}, pool the scored frames of all sequences instead of averaging the per-sequence AUCs. FP$^\star$, FP$^\star$-RGB, and RGBE run two refiner iterations per frame, and Cascade runs one per stage. Event6D, \thename, and \thename-E run two sub-steps of one iteration each.
FP$^\star$, FP$^\star$-RGB, RGBE, and the event stage of Cascade are trained with the recipe of \thename (\cref{tab:training}), adapted to their update rate, so the differences in \cref{tab:main} come mainly from the inputs and the architecture. Since these baselines update the pose once per RGB frame, their training windows span a full RGB interval instead of half of one, with the object motion resampled accordingly and the same 4--15\,ms synthetic exposure. None of them uses E2VID replacement ($p=0$).

\paragraph{FP$^\star$ and FP$^\star$-RGB}
Both are the FoundationPose refiner~\cite{wen2024foundationpose} with its architecture unchanged, fine-tuned as above. FP$^\star$ receives the RGB image and depth, whereas FP$^\star$-RGB receives zeroed depth in both training and testing. Both run FoundationPose's tracking loop unchanged.

\paragraph{RGBE}
RGBE uses the refiner of \thename. At each frame, the non-image channels receive the 5-bin voxel grid of the events of the preceding frame interval (33\,ms), warped to the RGB view with the same homography as \thename (\cref{sec:supp_alignment}). It uses neither E2VID frames nor the scale cue. RGBE is therefore the \emph{rgb+e} variant of \cref{tab:ablation}.

\paragraph{Cascade}
Following RGB-D-E~\cite{dubeau2020rgbde}, Cascade runs an event network followed by a frame-based refiner at every RGB frame. The first stage receives only the voxel grid of the events of the preceding frame interval, computed in the event camera's frame, so no RGB-event alignment is needed. Its pose is moved to the RGB camera with the calibrated extrinsics and refined by FP$^\star$-RGB. Cascade uses neither E2VID nor the scale cue.

\begin{figure}[t]
  \centering
  \includegraphics[width=\linewidth]{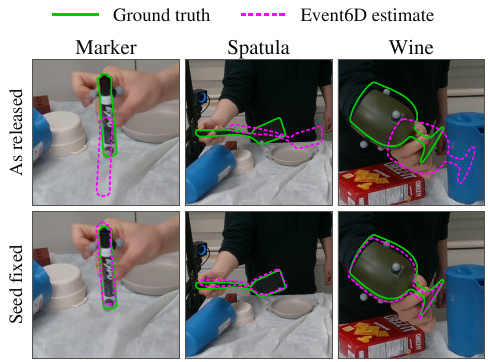}
  \caption{Ground-truth initialization bug in the released Event6D code~\cite{kang2026event6d}, before and after our one-line fix. The
  released code seeds the tracker with the ground-truth pose of the mesh in its original frame, while the tracker's
  state is the pose of the mesh centered on its bounding box, so the first tracked step is offset by the position of the
  bounding-box center. Each panel shows the first RGB frame after initialization, with the ground-truth contour (green) and Event6D's estimate (dashed magenta).}
  \label{fig:seedbug}
\end{figure}

\paragraph{Event6D}
We run the public code~\cite{kang2026event6d} with the released weights and the settings of its README. Event6D splits each RGB-D interval into $N$ sub-steps with $K$ refiner iterations each. We use $N{=}2$, $K{=}1$ instead of the default $N{=}4$, $K{=}2$, which matches both the refiner budget and the 60\,Hz sub-step rate of \thename. We also fix an initialization bug. The released code seeds the tracker with the ground-truth pose of the original mesh, whereas the tracker expects the mesh centered on its bounding box. This mismatch offsets the first estimate by 1.2 to 14.7\,cm, depending on the object (\cref{fig:seedbug}). Without this fix, the baseline's AUC is 5.1 points lower for ADD and 4.2 points lower for ADD-S. With the unmodified code and default settings, we reproduce the published results on the released data.

\paragraph{EDOPT}
EDOPT~\cite{glover2024edopt} tracks an object from events only, given its CAD model and initial pose. It aligns a rendered template of the object with an exponentially reduced ordinal surface (EROS)~\cite{glover2022luvharris} of the events, by a local search around the previous pose. Its public code is a live C++ module that depends on YARP~\cite{metta2006yarp} and on the proprietary Prophesee Metavision SDK, so we ported it to Python, following the released code and using the parameters of the authors' configurations. On the authors' dataset, our port reproduces their published results (\eg, mean errors of 0.71\,cm and $2.27^\circ$ for the ``dragon'' object, vs.\ 0.70\,cm and $2.30^\circ$ reported in~\cite{glover2024edopt}).
As EDOPT tracks in the event camera and updates the pose as fast as its hardware allows, we run it at fixed update rates of 300\,Hz, the rate reported by the authors, and 1000\,Hz, a more favorable setting. As shown in \cref{tab:supp_evtrack,tab:supp_evtrack_reset}, EDOPT is far less accurate and robust than \thename and \thename-E at both update rates and has 2.5--2.7$\times$ more failures than our weakest baseline (FP$^\star$-RGB). With ground-truth resets, EDOPT still loses the object more than 300 times on the Event6D dataset.

\begin{table}[t]
  \centering
  \caption{Comparison with the event-based trackers EDOPT~\cite{glover2024edopt} and BIAM~\cite{kang2024direct} without resets. AUC of ADD and ADD-S (max threshold 0.1\,m), median absolute error along each axis ($|\Delta x|$, $|\Delta y|$, $|\Delta z|$, in cm), and rotation error ($\Delta \theta$, in degrees) on the Event6D dataset~\cite{kang2026event6d} evaluated at 30\,Hz. BIAM's errors are large because it never recovers a lost track. \textbf{Bold}: best per column.}
  \label{tab:supp_evtrack}
  \small%
  \setlength{\tabcolsep}{2.7pt}
  \begin{tabular}{l cc cccc}
  \toprule
  & \multicolumn{2}{c}{AUC$_\uparrow$} & \multicolumn{4}{c}{Error$_\downarrow$} \\
  \cmidrule(lr){2-3} \cmidrule(lr){4-7}
  Method & ADD & ADD-S & $|\Delta x|$ & $|\Delta y|$ & $|\Delta z|$ & $\Delta \theta$ \\
  \midrule
  EDOPT\textsubscript{300\,Hz}~\cite{glover2024edopt} & 2.5 & 4.2 & 9.9 & 4.6 & 62.6 & 77.1 \\
  EDOPT\textsubscript{1000\,Hz}~\cite{glover2024edopt} & 3.0 & 4.6 & 10.1 & 3.5 & 74.4 & 83.4 \\
  BIAM~\cite{kang2024direct} & 10.5 & 13.3 & 221.4 & 132.3 & 1766.0 & 101.2 \\
  \midrule
  \rowcolor{gray!12}
  \thename-E (ours) & \textbf{48.0} & 68.9 & \textbf{0.6} & 0.6 & 2.7 & \textbf{10.0} \\
  \rowcolor{gray!12}
  \thename (ours) & 47.9 & \textbf{71.3} & 0.7 & \textbf{0.4} & \textbf{2.6} & 12.6 \\
  \bottomrule
  \end{tabular}
\end{table}

\begin{table}[t]
  \centering
  \caption{Comparison with the event-based trackers EDOPT~\cite{glover2024edopt} and BIAM~\cite{kang2024direct} on tracking failure count and AUC of ADD and ADD-S (max threshold 0.1\,m) with resets on the Event6D dataset~\cite{kang2026event6d} evaluated at 30\,Hz. Failures are defined in \cref{sec:exp_method}. \textbf{Bold}: best per column.}
  \label{tab:supp_evtrack_reset}
  \setlength{\tabcolsep}{4pt}
  \begin{tabular}{l c cc}
    \toprule
    Method & Failures$_\downarrow$ & ADD$_\uparrow$ & ADD-S$_\uparrow$ \\
    \midrule
    EDOPT\textsubscript{300\,Hz}~\cite{glover2024edopt} & 337 & 24.6 & 40.9 \\
    EDOPT\textsubscript{1000\,Hz}~\cite{glover2024edopt} & 319 & 30.9 & 45.6 \\
    BIAM~\cite{kang2024direct} & 325 & 36.1 & 49.9 \\
    \midrule
    \rowcolor{gray!12}
    \thename-E (ours) & 52 & 59.9 & 77.2 \\
    \rowcolor{gray!12}
    \thename (ours) & \textbf{34} & \textbf{60.4} & \textbf{78.9} \\
    \bottomrule
  \end{tabular}
\end{table}

\paragraph{BIAM}
BIAM~\cite{kang2024direct} also tracks an object from events only, given its model, initial pose, and initial velocity. It accumulates events into frames and aligns them with the brightness increments predicted from a rendering of the model and the estimated motion. Its public code depends on ROS~\cite{quigley2009ros} and on a non-public rendering library, so we ported it to Python, following the released code and configuration, and rendered the model with the same renderer as \thename. The optical flow uses the paper's equation, as the released code omits a factor in one of its terms. The data behind BIAM's quantitative results are not public, except for Traj.~1 of the room dataset of Bryner~\etal~\cite{bryner2019event,gallego2018event}, on which our port reaches median errors of 3.5\,cm and $1.0^\circ$, vs.\ 2.34\,cm and $0.78^\circ$ reported in~\cite{kang2024direct}. Our port may therefore understate the accuracy of BIAM, but not enough to explain its gap to our methods on the Event6D dataset (\cref{tab:supp_evtrack,tab:supp_evtrack_reset}).
BIAM updates the pose once per window of events, so its update rate follows the event rate on the object, with an average pose update rate of 222\,Hz on the Event6D dataset. This rate is in recording time, since BIAM does not run in real time: its authors report 0.63\,s per event window~\cite{kang2024direct}. As shown in \cref{tab:supp_evtrack,tab:supp_evtrack_reset}, BIAM reaches higher AUCs than EDOPT but never recovers a lost track, so its median errors are far larger, and it has 2.6$\times$ more failures than FP$^\star$-RGB. Since neither tracker follows the object reliably on the Event6D dataset, the main paper compares our methods with learned event-based baselines built on the same refiner, RGBE and Cascade (\cref{sec:exp_method}).

\section{Results with a 0.1\textit{d} maximum threshold}
\label{sec:supp_01d}

The main paper reports the AUC~\cite{xiang2018posecnn} of ADD and ADD-S~\cite{hinterstoisser2012model} with an absolute maximum threshold of 0.1\,m (\cref{sec:exp_method}). For comparison with prior work, which uses the relative threshold $0.1d$~\cite{hinterstoisser2012model}, where $d$ is the object diameter, \cref{tab:auc_0p1d_all,tab:auc_0p1d_fast} report results at both thresholds over all frames and on the fastest 20\% of frames. For the objects of the Event6D dataset, $0.1d$ ranges from 1.2 to 3.2\,cm, which is three to eight times stricter than 0.1\,m. The failure counts of \cref{tab:failures} do not depend on this threshold.

\paragraph{All frames}
With the $0.1d$ threshold, the AUCs of all methods drop, but those of passive-sensor methods drop much more. Active-sensor methods keep about half of their 0.1\,m ADD, whereas passive-sensor methods keep only about a fifth of it and all fall below 10 ADD. Among passive-sensor methods, \thename-E is the best on both metrics. \thename is on par with Cascade in ADD and leads it by 1.4 points in ADD-S. The margins of our methods over the passive baselines are thus much smaller than at 0.1\,m, while FP$^\star$-RGB and RGBE remain the two weakest passive-sensor methods.

\paragraph{Fastest frames}
By contrast, our methods keep a clear margin on the fastest 20\% of frames. The passive baselines all stay below 3 ADD, whereas \thename-E keeps 9.9 ADD and more than doubles the ADD-S of Cascade, the best passive baseline. In ADD-S, \thename-E nearly matches Event6D, which uses a depth sensor, but it remains well below it in ADD (9.9 vs.\ 19.6). As at 0.1\,m, \thename-E is ahead of \thename on these frames, which is consistent with its blur-free inputs.

\paragraph{Effect of depth error}
Depth error explains why passive-sensor methods drop much more than active-sensor methods at $0.1d$. As shown in \cref{fig:delta_boxplot_abs}, depth is the dominant component of the translation error of every passive-sensor method. Excluding FP$^\star$-RGB, which often loses the object, their median lateral errors are at most 1.4\,cm, while their median depth errors range from 2.6\,cm (\thename) to 6.5\,cm (RGBE), as large as or larger than the $0.1d$ threshold itself (1.2--3.2\,cm). As \cref{fig:metric} illustrates, a depth error of $0.1d$ is barely visible in the image, yet it gives an ADD accuracy of 0 at this threshold. The $0.1d$ threshold thus strongly penalizes the depth error inherent to passive sensing, as also observed by Manhardt~\etal~\cite{manhardt2018deep}, while the 0.1\,m threshold and the failure counts better reflect whether the object is tracked.

\begin{table}[t]
  \centering
  \caption{AUC of ADD and ADD-S with a maximum threshold of 0.1\,m and of $0.1d$, where $d$ is the object diameter, on the Event6D dataset~\cite{kang2026event6d} evaluated at 30\,Hz. AUCs are pooled over the frames. All methods get two refiner passes per RGB frame. Active-sensor methods are for reference only. \textbf{Bold}: best among passive-sensor methods.}
  \label{tab:auc_0p1d_all}
  \setlength{\tabcolsep}{4pt}
  \begin{tabular}{l cc cc}
    \toprule
    & \multicolumn{2}{c}{0.1\,m} & \multicolumn{2}{c}{$0.1d$} \\
    \cmidrule(lr){2-3} \cmidrule(lr){4-5}
    Method & ADD$_\uparrow$ & ADD-S$_\uparrow$ & ADD$_\uparrow$ & ADD-S$_\uparrow$ \\
    \midrule
    \multicolumn{5}{@{}l}{\textit{Active sensors}} \\
    FP$^\star$~\cite{wen2024foundationpose} & 61.6 & 77.4 & 30.0 & 53.5 \\
    Event6D~\cite{kang2026event6d} & 48.5 & 56.3 & 26.3 & 40.3 \\
    \midrule
    \multicolumn{5}{@{}l}{\textit{Passive sensors only}} \\
    FP$^\star$-RGB~\cite{wen2024foundationpose} & 18.1 & 27.8 &  4.0 &  9.5 \\
    RGBE                & 29.0 & 44.2 &  6.3 & 13.8 \\
    Cascade             & 39.1 & 54.9 &  8.9 & 20.5 \\
    \rowcolor{gray!12}
    \thename-E (ours) & \textbf{48.0} & 68.9 & \textbf{9.3} & \textbf{23.9} \\
    \rowcolor{gray!12}
    \thename (ours) & 47.9 & \textbf{71.3} &  8.8 & 21.9 \\
    \bottomrule
  \end{tabular}
\end{table}

\begin{table}[t]
  \centering
  \caption{AUC of ADD and ADD-S with a maximum threshold of 0.1\,m and of $0.1d$, where $d$ is the object diameter, on the fastest 20\% of frames (37.3--85.4\,px/frame) of the Event6D dataset~\cite{kang2026event6d} evaluated at 30\,Hz. All methods get two refiner passes per RGB frame. Active-sensor methods are for reference only. \textbf{Bold}: best among passive-sensor methods.}
  \label{tab:auc_0p1d_fast}
  \setlength{\tabcolsep}{4pt}
  \begin{tabular}{l cc cc}
    \toprule
    & \multicolumn{2}{c}{0.1\,m} & \multicolumn{2}{c}{$0.1d$} \\
    \cmidrule(lr){2-3} \cmidrule(lr){4-5}
    Method & ADD$_\uparrow$ & ADD-S$_\uparrow$ & ADD$_\uparrow$ & ADD-S$_\uparrow$ \\
    \midrule
    \multicolumn{5}{@{}l}{\textit{Active sensors}} \\
    FP$^\star$~\cite{wen2024foundationpose} & 54.5 & 72.0 & 23.8 & 43.7 \\
    Event6D~\cite{kang2026event6d} & 35.7 & 41.7 & 19.6 & 27.0 \\
    \midrule
    \multicolumn{5}{@{}l}{\textit{Passive sensors only}} \\
    FP$^\star$-RGB~\cite{wen2024foundationpose} &  9.3 & 13.9 &  1.6 &  4.8 \\
    RGBE                & 21.5 & 38.8 &  2.3 &  8.7 \\
    Cascade             & 28.7 & 42.6 &  2.9 & 11.7 \\
    \rowcolor{gray!12}
    \thename-E (ours) & \textbf{54.4} & \textbf{76.1} & \textbf{9.9} & \textbf{26.2} \\
    \rowcolor{gray!12}
    \thename (ours) & 52.4 & 73.8 &  5.2 & 19.5 \\
    \bottomrule
  \end{tabular}
\end{table}

\section{Scale-cue analysis}
\label{sec:supp_scalecue}

\Cref{tab:supp_clamp} studies two factors of the scale-cue adjustment: the quality of the mask $M$ and the clamp $\gamma$. To isolate segmentation errors, we replace the segmenter's mask with an oracle, the silhouette of the CAD model rendered at the ground-truth pose, and leave the rest of the pipeline unchanged. Unlike the predicted mask, this silhouette is not occluded by the hand, so the oracle also removes the bias that occlusions introduce in the area ratio. We vary $\gamma$ from 1\% to 5\% and also apply the scale factor $s$ without clamping (``none'').

\paragraph{Mask quality}
With the oracle silhouette, the AUCs of both methods increase at every $\gamma$. At the 2\% clamp used in the main paper, ADD rises from 47.9 to 53.2 for \thename and from 48.0 to 59.1 for \thename-E. The gain is twice as large for \thename-E, whose segmenter runs on E2VID reconstructions instead of RGB frames. This supports the explanation given in \cref{sec:ablation}, which hypothesized that the scale cue helps the event-only variants less because the off-the-shelf segmenter is less accurate on reconstructed frames. With the oracle silhouette, \thename-E reaches higher AUCs than \thename at every $\gamma$, while \thename still has fewer failures. As in the main paper, the RGB frames mainly reduce tracking failures.

\paragraph{Clamp}
The best clamp depends on the quality of the mask. With the oracle silhouette, looser clamps perform better, as an accurate mask can correct the depth faster. Removing the clamp is slightly worse than $\gamma = 5\%$, likely because the area ratio also reflects rotation and lateral errors of the estimated pose, which the adjustment then attributes to depth.
With the segmenter's mask, the clamp mainly limits the effect of segmentation errors. For \thename, the 2\% clamp gives the best AUCs and the fewest failures, and every tested $\gamma$ improves over the variant without the scale cue (\cref{tab:ablation}). For \thename-E, the AUCs increase and the failures decrease as the clamp tightens. Without a clamp or with $\gamma = 5\%$, the scale cue degrades \thename-E below the variant without it (\cref{tab:ablation}), and $\gamma = 2\%$ gives only a marginal gain ($+$0.3 ADD). With $\gamma = 1\%$, \thename-E would reach 52.3 ADD and 71.4 ADD-S, above both of our methods in \cref{tab:main}, though still with more failures than \thename (50 vs.\ 34). We selected $\gamma = 2\%$ on the evaluation sequences and use it for both methods in the main paper, but these results suggest choosing $\gamma$ according to how reliable the segmenter is on the input frames, \eg, tighter for reconstructed frames.

\begin{table}[t]
  \centering
  \caption{Effect of the scale-cue clamp $\gamma$ (maximum change of the object depth per update) and of the mask quality. AUC of ADD and ADD-S (max threshold 0.1\,m) without resets and tracking failure count with resets on the Event6D dataset~\cite{kang2026event6d} evaluated at 30\,Hz, with the segmenter's predicted mask and with the ground-truth silhouette. \emph{none}: no clamp. Gray: the clamp of the main paper (2\%). \textbf{Bold}: best per method and column.}
  \label{tab:supp_clamp}
  \setlength{\tabcolsep}{3.4pt}
  \begin{tabular}{l ccc ccc}%
  \toprule
  & \multicolumn{3}{c}{Predicted mask} & \multicolumn{3}{c}{Ground-truth silhouette} \\
  \cmidrule(lr){2-4} \cmidrule(lr){5-7}
  $\gamma$ & ADD$_\uparrow$ & ADD-S$_\uparrow$ & Fail.$_\downarrow$ & ADD$_\uparrow$ & ADD-S$_\uparrow$ & Fail.$_\downarrow$ \\
  \midrule
  \multicolumn{7}{@{}l}{\textit{\thename}} \\
  none & 44.8 & 68.2 & 40 & 56.2 & 77.5 & 36 \\
  5\% & 45.6 & 69.2 & 39 & \textbf{57.2} & \textbf{78.5} & \textbf{32} \\
  \rowcolor{gray!12}
  2\% & \textbf{47.9} & \textbf{71.3} & \textbf{34} & 53.2 & 77.2 & 33 \\
  1\% & 46.7 & 68.5 & 38 & 49.4 & 69.9 & 39 \\
  \midrule
  \multicolumn{7}{@{}l}{\textit{\thename-E}} \\
  none & 36.4 & 56.1 & 84 & 60.7 & 79.8 & \textbf{38} \\
  5\% & 40.3 & 64.7 & 55 & \textbf{61.0} & \textbf{80.4} & \textbf{38} \\
  \rowcolor{gray!12}
  2\% & 48.0 & 68.9 & 52 & 59.1 & 79.0 & 41 \\
  1\% & \textbf{52.3} & \textbf{71.4} & \textbf{50} & 57.7 & 75.8 & 44 \\
  \bottomrule
  \end{tabular}
\end{table}

\section{Qualitative results}
\label{sec:supp_qual}
\begin{figure*}[p]
  \centering
  \includegraphics[width=\textwidth,height=0.9\textheight,keepaspectratio]{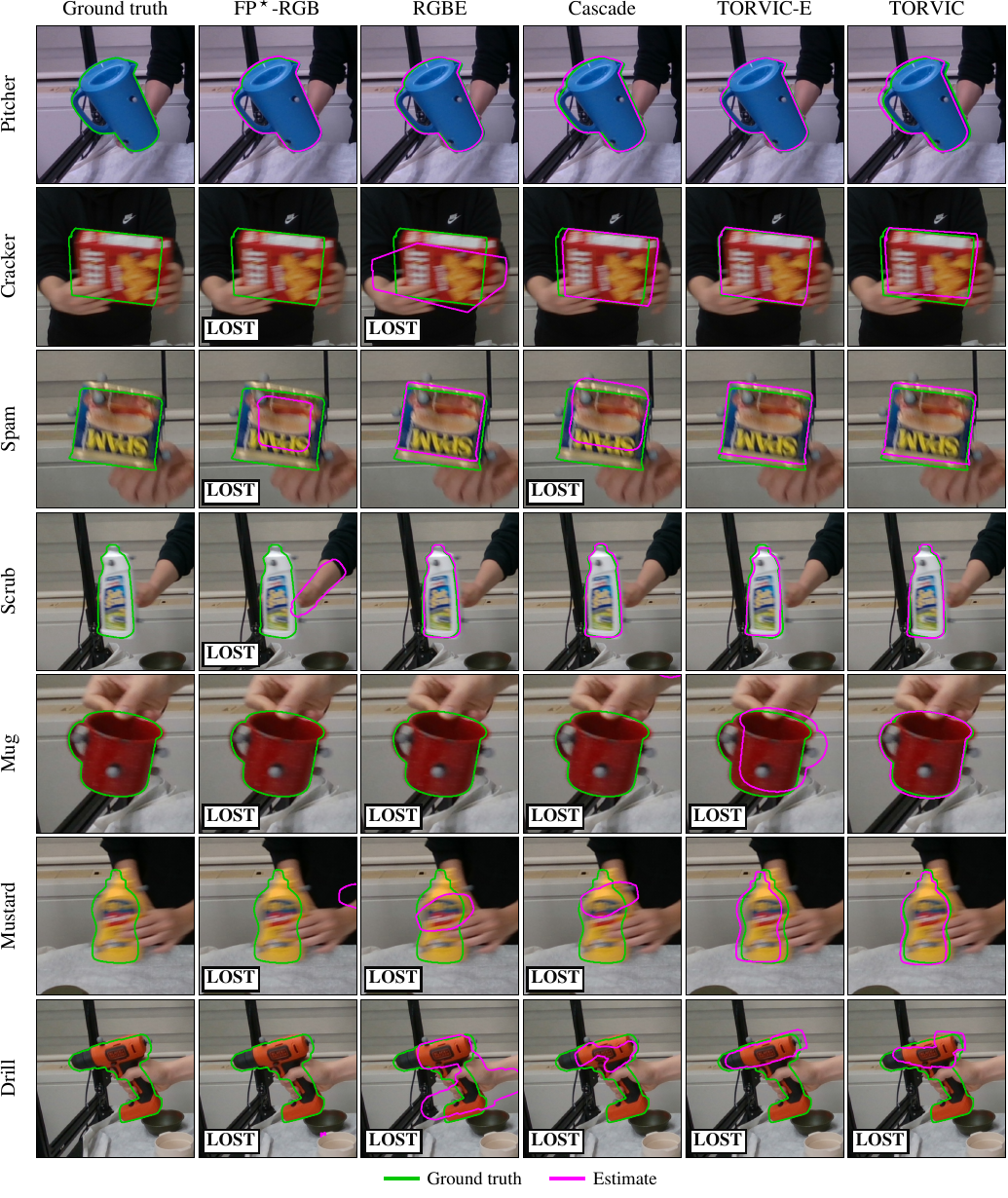}
  \caption{Qualitative results of the passive-sensor methods on seven sequences of the corrected Event6D dataset~\cite{kang2026event6d}, with the ground-truth (green) and estimated (magenta) contours on a crop of one frame per sequence. \textbf{LOST} marks the methods whose estimate in this frame exceeds the failure thresholds of \cref{sec:exp_method} ($\Delta\theta > 45^\circ$ or ADD-S $> 0.3d$). All methods follow the pitcher. FP$^\star$-RGB~\cite{wen2024foundationpose} loses the object in the six other sequences, and RGBE and Cascade in four of them, often on blurred frames (\eg, mug and mustard). \thename follows the object in every sequence except drill, where all methods are lost. \thename-E also follows the mustard bottle but loses the mug.}
  \label{fig:qualitative_multi}
\end{figure*}

Our \projectpage includes a video viewer that compares \thename and \thename-E with the passive-sensor baselines (FP$^\star$-RGB, RGBE, and Cascade) on all 13 sequences of the corrected Event6D dataset. For each sequence, it overlays the ground-truth and estimated object contours of each method on the full RGB frames, both without resets (as in \cref{tab:main}) and with the reset protocol of \cref{tab:failures}, and reports the corresponding per-sequence metrics. \Cref{fig:qualitative_multi} shows one frame from seven of these sequences for the same methods. We encourage readers to view these videos, which illustrate the improved robustness and accuracy of our methods over the passive-sensor baselines, particularly under fast motion.

\clearpage %

\end{document}